\documentclass[preprint, 5p, times, twocolumn]{elsarticle}
\usepackage{amssymb}

\usepackage{amsmath}
\usepackage{url}
\usepackage{hyperref}

\usepackage[labelfont=bf]{caption}
\usepackage{subcaption}
\usepackage{booktabs}
\usepackage{listings}
\DeclareMathOperator*{\argmax}{arg\,max}

\DeclareMathOperator*{\corr}{corr}

\newtheorem{theorem}{Theorem}

\newtheorem{definition}[theorem]{Definition}
\newtheorem{proposition}[theorem]{Proposition}
\newdefinition{rmk}{Remark}
\newproof{pf}{Proof}
\newproof{pot}{Proof of Theorem \ref{thm}}

\journal{Information Fusion}

\begin{document}

\begin{frontmatter}



\title{A Measure of Cross-Modal Deviation: Quantifying Adherence to Cross-Modal Patterns in the Comparison of Multimodal Datasets}


\author[1]{Mads Benjamin Nielsen}
\ead{madsb17@student.sdu.dk}

\author[1]{Daniel Skovgaard Rasmussen}
\ead{daras24@student.sdu.dk}

\author[2]{Francesco {De Luca}} % orcid=0009-0006-3474-8692
\ead{francesco.deluca@dimes.unical.it}

\author[1]{Connor Simpson} % orcid=0000-0003-4113-0859,
\ead{simpson@imada.sdu.dk}

\author[1]{Muhammad Rajabinasab} % orcid=0009-0006-7045-3998,
\ead{rajabinasab@imada.sdu.dk}

\author[1]{Anton Danholt Lautrup\corref{cor1}} % orcid=0000-0002-9228-2417,
\ead{lautrup@imada.sdu.dk}

\affiliation[1]{organization={Department of Mathematics and Computer Science, University of Southern Denmark},
            city={Odense},
%          citysep={}, % Uncomment if no comma needed between city and postcode
            country={Denmark}}

\affiliation[2]{organization={Department of Computer Engineering, Modeling, Electronics and Systems, University of Calabria},
            city={Rende},
%          citysep={}, % Uncomment if no comma needed between city and postcode
            country={Italy}}

\cortext[cor1]{Corresponding author}

%% Abstract
\begin{abstract}
Data science and statistics are increasingly shifting toward multimodal data, challenging fundamental procedures that rely on similarity or proximity measures. Quantifying how similar two multimodal datasets or subgroups are matters throughout information fusion, for example, in deciding whether sources can be pooled, monitoring multi-sensor streams for drift or degradation, and validating synthetic data. Existing approaches either treat modalities independently or depend on task-specific heuristics, and, to our knowledge, no general measure of inter-dataset cross-modal similarity exists.
We introduce Cross-Modal Deviation (XMD), a measure based on Canonical Correlation Analysis (CCA). Features from off-the-shelf, modality-specific extractors are projected onto correlated components fitted on a reference dataset. Comparing the correlation structure of the reference with that of a query dataset under the same projections yields a measure of deviation from established cross-modal patterns, applicable to virtually any paired-modality datasets.
We study the key properties of XMD and demonstrate it on tabular, image, text, video and time-series data by providing four example applications: (i) evaluating realistic multimodal synthetic data, (ii) detecting cross-modal drifts, (iii) assessing the consistency of LLM-generated free-text descriptions, and (iv) detecting lip-sync discrepancies, audio de-synchronisation and fabricated footage in speech recordings. XMD fills a gap in the literature where no suitable measure exists and offers complementary insight where tailored measures do, providing a principled and general tool for assessing cross-modal consistency between datasets.
\end{abstract}

% \includegraphics{figure1_overview.pdf}

% \begin{highlights}
% \end{highlights}

%% Keywords
\begin{keyword}
Multimodal Data  \sep Cross-Modal Drift \sep Multimodal Quality Assessment \sep Multimodal Alignment \sep Synthetic Data Evaluation \sep Evaluation Measure \sep Similarity Measure 


\end{keyword}

\end{frontmatter}



\section{Introduction}\label{sec:intro}
In recent years, applications relying on information fusion and multimodal data have grown rapidly, with observations arising from heterogeneous sources such as text, images, graphs, audio, temporal signals, or high-dimensional sensor measurements. These settings challenge many classical data science methodologies, and while effective tools exist within individual modalities, few solutions bridge or describe the modality gap itself~\cite{Li2026_fusion}. At the same time, inter-dataset similarity measures have emerged as important tools for comparing datasets at the distribution level, supporting tasks such as data retrieval~\cite{Radford2021_clip}, data evaluation~\cite{Rajabinasab2025_pca}, transfer learning, and many others~\cite{Stolte2024_surv}. By capturing meaningful similarities and differences between datasets, these measures drive insights and enable new applications across disciplines. 

\begin{figure}
    \centering \vspace*{-3mm}
    % Single column figure
    \includegraphics[width=0.98\columnwidth]{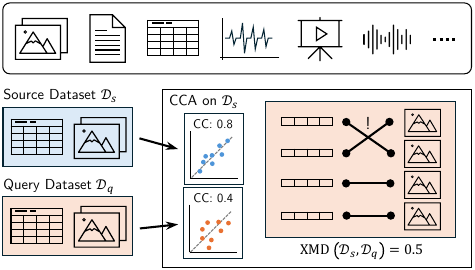}
    \caption{\textbf{A Measure of Cross-Modal Deviation.} The proposed measure, \emph{XMD}, takes a two-view reference (source) and query datasets, conducts a canonical correlation analysis based on the two views present in the reference data and measures the degree to which the query dataset's cross-modal patterns deviate from these. The measure supports diverse data types by utilising existing feature extraction techniques before conducting the canonical correlation analysis. }
    \label{fig:overview}
\end{figure}

In information fusion, the benefit of combining modalities rests on the assumption that they carry consistent and complementary information about the same underlying entities. In practice, this assumption is fragile, as modalities may be noisy, incomplete, imbalanced, or vary in quality over time~\cite{Zhang2026_lowquality}. In domains such as healthcare, where imaging, free text, physiological time series, and tabular records are combined for clinical decisions~\cite{Krones2025_health}, a mismatch between sources propagates directly to downstream decisions. Quality assessment is nevertheless performed mostly per modality, and a dataset whose individual modalities are realistic may still pair them incorrectly. Whether two multimodal datasets share the same relation between their modalities is therefore a question distinct from whether their marginal distributions agree.

This question arises in several settings connected to information fusion. Realistic synthetic data are increasingly generated to augment or replace sensitive sources prior to fusion~\cite{Cai2025_dpsyn}, yet multimodal synthetic data are typically evaluated one modality at a time, so a generator may score well while ignoring how the modalities co-vary. In data streams, fusion-based learners are designed to adapt to concept drift~\cite{Barboza2025_incades}, whereas monitoring for drift that alters the relation between views, as opposed to the marginal distribution of a single view, has received little attention. In audiovisual forensics, manipulated content is inherently multimodal, and forensic methods increasingly combine visual and acoustic evidence~\cite{LizLopez2024_avmanip}. In each case, the property of interest is adherence to an established cross-modal structure, assessed for a dataset, a batch, or a recording rather than for a single pair.

These settings share a common requirement: a reference dataset whose cross-modal patterns are trusted, a query dataset to be compared against it, and a measure that is agnostic to the modalities involved, interpretable in terms of which patterns are violated, and (computationally) inexpensive enough to be applied repeatedly. Embedding-based compatibility scores~\cite{Hessel2021_clipscore} and conditional extensions of distributional similarity metrics~\cite{DeVries2019_fjd} address parts of this for specific tasks and modality pairs, but neither is generalisable to be applied across diverse applications of information fusion.

In this work, we propose a novel measure of cross-modal dissimilarity for comparing multimodal datasets in a flexible, modality-agnostic manner (see Figure~\ref{fig:overview}). Our approach, which we call Cross-Modal Deviation (XMD), leverages Canonical Correlation Analysis (CCA;~\cite{Hotelling1936}) to construct a correlated projection space based on third-party feature representations for each modality. By comparing the induced correlation structure between two multimodal datasets, the proposed measure captures deviations from cross-modal patterns and enables interpretation of misalignment. We show that the proposed measure provides meaningful comparisons in several application scenarios while retaining desirable theoretical and computational properties.

\section{Related Works} % ~1½-2 page
Currently, measures of inter-dataset similarity and divergence are predominantly defined within single modalities, with only a limited number of works extending to the multimodal setting. The most closely related works are still inherently different and aim for different goals, namely the literature which lies in multimodal alignment and fusion, where the primary focus is on learning joint embedding spaces that bring heterogeneous data types, such as images and text, into a shared representation space~\cite{Li2026_fusion, Dong2026_img_text_matching}. In this context, similarity is typically computed between learned embeddings, enabling cross-modal comparisons. 

A prominent example is CLIPScore~\cite{Hessel2021_clipscore}, which measures image–text compatibility as the cosine similarity between CLIP embeddings and is widely used to evaluate caption quality. More broadly, a large body of work adopts embedding-based similarity as a proxy for measuring multimodal relationships.

Beyond direct embedding comparisons, several approaches attempt to capture more complex relationships between modalities. Basile et al.~\cite{Basile2025_ID} propose a measure based on intrinsic dimensionality and correlation to detect non-linear dependencies in high-dimensional spaces, demonstrating its applicability to assessing similarity between different data views, such as visual and textual representations. Similarly, Wu et al.~\cite{Wu2013_omdsl} introduce an online multimodal deep similarity learning framework that learns non-linear transformations between modalities using deep neural networks, with a focus on cross-modal retrieval tasks. In the context of generative modelling, extensions of distributional similarity metrics have also been proposed: Fréchet Joint Distance (FJD)~\cite{DeVries2019_fjd} and Conditional FID (CFID)~\cite{Soloveitchik2021} adapt the Fréchet distance to paired image–text data by operating in joint or conditional embedding spaces for producing global summary measures.

While these works provide valuable insights into multimodal similarity, they are largely tailored to specific modalities and focus on alignment or compatibility within a shared embedding space. As such, they do not directly address the problem of comparing datasets in terms of their cross-modal relationships. To the best of our knowledge, a general, practical, and modality-agnostic framework for measuring inter-dataset cross-modal (dis)similarity has not been explored before. Our work aims to fill this gap by quantifying (dis)similarity in terms of deviation from the cross-modal structure of a reference set.

\section{Canonical Correlation Analysis}\label{sec:cca}
Our proposed measure relies on Canonical Correlation Analysis (CCA), which is a standard statistical method, attributed to \cite{Hotelling1936}, that offers a principled way to align features from different distributions. In this section, we provide a brief introduction to CCA and discuss the central concepts and introduce common terminology.

At a high level, CCA considers two sets of random variables with a joint distribution and analyses the correlations between them. The objective is to find a new coordinate system in the space of each set of variables such that the new coordinates produce the system of maximised correlations~\cite{Anderson2003}. This makes CCA particularly attractive in exploratory or unsupervised data analysis when multiple views of data are available, specifically if the investigator is interested in relating these. For deep learning with latent embeddings, CCA has, for example, been suggested for image retrieval tasks~\citep{Hardoon2004_retr}, multilingual text retrieval~\cite{Vinokourov2002_text}, and for similarity tasks in neural network representations~\cite{Kornblith2019}. In life sciences, CCA is widely used in fields ranging from neuroimaging to bioinformatics~\cite{Hardoon2007_fmri, Waaijenborg2009_snps, FangL2016_jcca}. Many of these examples show that analysis based on canonical variates can increase prediction accuracy in downstream tasks.

The following theoretical overview borrows from \cite{Anderson2003}, where a more rigorous walk-through with proofs and additional properties can be found. 

Let $\mathbf{X} \in \mathbb{R}^{n \times d}$ and $\mathbf{Y} \in \mathbb{R}^{n \times d'}$ be two centred data matrices of $N$ paired observations (rows) of $d$ and $d'$ variables (columns), with covariance matrices $\mathbf{\Sigma}_{xx} = \frac{1}{n-1}\mathbf{X}^T\mathbf{X}$ and $\mathbf{\Sigma}_{yy} = \frac{1}{n-1}\mathbf{Y}^T\mathbf{Y}$, assumed nonsingular, and cross-covariance matrix $\mathbf{\Sigma}_{xy} = \frac{1}{n-1}\mathbf{X}^T\mathbf{Y}$. The objective is to identify \emph{canonical directions} (projection vectors) $\mathbf{a}_i \in \mathbb{R}^{d}$ and $\mathbf{b}_i \in \mathbb{R}^{d'}$ that define the \emph{canonical variates} $\mathbf{u}_i = \mathbf{X}\mathbf{a}_i \in \mathbb{R}^{n}$ and $\mathbf{v}_i = \mathbf{Y}\mathbf{b}_i \in \mathbb{R}^{n}$, such that the \emph{canonical correlation} $\rho_i = \corr(\mathbf{u}_i, \mathbf{v}_i)$ is maximised. We use the index $i$ to differentiate individual pairs of canonical variates. To find the first set of canonical directions, we optimise
\begin{equation}
    (\mathbf{a}_1,\ \mathbf{b}_1) = \argmax_{\mathbf{a},\mathbf{b}}\ \corr(\mathbf{X}\mathbf{a},\ \mathbf{Y}\mathbf{b}).
\end{equation}
Since the objective is invariant to positive rescaling of the canonical directions, we can constrain the projections to have unit variance, which simplifies the above to
\begin{equation}
    (\mathbf{a}_1,\ \mathbf{b}_1) = \argmax_{\mathbf{a}^T\mathbf{\Sigma}_{xx}\mathbf{a}=\mathbf{b}^T\mathbf{\Sigma}_{yy}\mathbf{b}=1}\ \mathbf{a}^T\mathbf{\Sigma}_{xy}\mathbf{b}.
\end{equation}
Each subsequent pair maximises the same objective but introduces the additional constraint that they are uncorrelated with all of the previous ones, $\mathbf{a}_i^T\mathbf{\Sigma}_{xx}\mathbf{a}_j = \mathbf{b}_i^T\mathbf{\Sigma}_{yy}\mathbf{b}_j = 0$ for $j < i$, yielding at most $\min(n, m)$ pairs with $\rho_1 \geq \rho_2 \geq \dots \geq 0$. However, we usually keep only the top $k$ components, based on the strength of the canonical correlations, for example, at $\rho_k>0.3$. Components with lower canonical correlation are not considered substantial enough to warrant building a theory or an operational model around.

The optimisation problem described above can be reformulated into maximising $\mathrm{tr}(\mathbf{A}^T\mathbf{\Sigma}_{xy}\mathbf{B})$ subject to $\mathbf{A}^T\mathbf{\Sigma}_{xx}\mathbf{A}=\mathbf{B}^T\mathbf{\Sigma}_{yy}\mathbf{B}=\mathbf{I}$, where $\mathbf{A}=[\mathbf{a}_1,\dots,\mathbf{a}_k]$ and $\mathbf{B}=[\mathbf{b}_1,\dots,\mathbf{b}_k]$ are matrices consisting of the top $k$ canonical directions.

To explain and interpret the canonical variates, it is customary to use the \emph{canonical loadings}, $\mathbf{\Sigma}_{xx}\mathbf{a}_i,\ \mathbf{\Sigma}_{yy}\mathbf{b}_i$, rather than the canonical directions, as the latter are unstable under multicollinearity~\cite{Gu2018_loadings}. For standardised variables, the loadings directly reveal how much an individual variable correlates with the canonical variate.

When applied to low-dimensional datasets, CCA usually provides a dependable analysis. However, when the number of dimensions increases beyond the number of instances, or if the cross-modal patterns are strongly non-linear, traditional CCA methods are no longer appropriate~\cite{Chalise2012_scca, Basile2025_ID}. To overcome these constraints, various extensions have been developed, such as sparse~\cite{Chalise2012_scca, FangL2016_jcca}, non-linear kernel-based~\cite{Melzer2001_kcca} and deep learning~\cite{Andrew2013_dcca} variants, and the stability of the method has been improved with various regularisation constraints~\cite[e.g., ][]{FangL2016_jcca, Chalise2012_scca, Waaijenborg2009_snps}. Moreover, CCA has been generalised to three or more sets of variables in \cite{Carroll1968_gcca}. In the present work, we leave the advanced CCA variants for future explorations.

\section{Introducing Cross-Modal Deviation}\label{sec:xmd}
Our proposed measure of cross-modal deviation is rooted in the theory of CCA described above. In particular, CCA's ability to find a common frame of reference for the two dataset views prompts the natural extension of seeing what happens if another dataset is projected along the same canonical directions. Intuitively, if the query data shares the same cross-modal patterns as the source data, the difference between the canonical correlations of the source data and the correlations of the projected query data should be low; on the other hand, if the query data is not correctly aligned between its two views, or if its cross-modal relation differs from that of the source data, then this difference will be more pronounced. 

Consider two datasets, $\mathcal{D}_s\subset \mathbb{R}^{d}\times\mathbb{R}^{d'}$ and $\mathcal{D}_q\subset \mathbb{R}^{d}\times\mathbb{R}^{d'}$, source and query dataset, respectively. Both datasets have two views $(\mathbf{X}_s,\ \mathbf{Y}_s)$ and $(\mathbf{X}_q,\ \mathbf{Y}_q)$, with $n_s$ and $n_q$ observations, respectively. CCA~has been applied to the source dataset, and the top $k$ canonical directions~$\mathbf{a}_i,\ \mathbf{b}_i$, $i=1,\dots,k$, have been collected with a threshold $\theta$ such that correlations of the canonical variates $\rho_{i,s}=\corr(\mathbf{X}_s\mathbf{a}_i,\ \mathbf{Y}_s\mathbf{b}_i) >\theta$. From this, we can formulate a basic measure of cross-modal deviation as the weighted average absolute difference between the correlation of the source canonical variates and the correlations in the projection of the query data onto the canonical directions.

\begin{definition}
For the system described above, the average deviation in the canonical correlations is defined as
\begin{equation}\label{eq:basic}
\begin{split}
    \overline{\Delta\rho}_\mathrm{cca}(\mathcal{D}_s,\mathcal{D}_q)=\sum_{{i=1}}^kw_i\left|\rho_{i,s}-\rho_{i,q}\right|,
\end{split}
\end{equation}
where $\rho_{i,q}=\corr(\mathbf{X}_q\mathbf{a}_i,\ \mathbf{Y}_q\mathbf{b}_i)$ and $w_{i}=\rho_{i,s}/\sum_{{j=1}}^k\rho_{j,s}$.
\end{definition}
We use a weighted average with respect to the source correlations so that the cross-modal patterns with stronger relationships are emphasised over weaker pattern effects (e.g., modelling noise). A low value is better.

The basic formulation above in principle supports values $\overline{\Delta\rho}_\mathrm{cca}(\mathcal{D}_s,\mathcal{D}_q)\in[0,\ 2]$; since $\theta<\rho_{i,s}\leq 1$ and $\rho_{i,q}\in[-1,\ 1]$. A query dataset whose cross-modal structure is unrelated to the source projections ($\rho_{i,q}\approx 0$), yields $\overline{\Delta\rho}_\mathrm{cca}(\mathcal{D}_s,\mathcal{D}_q)\approx\sum_{i=1}^k w_i\rho_{i,s}$, which is a value close to $1$ when the included cross-modal patterns of source data are strong, but may in principle range all the way down to zero if only a weak signal is present. As a result, raw values of the measure above are neither comparable across different datasets nor interpretable against a common baseline. We resolve this by correcting the measure for chance, expressing it relative to its expected value when the query carries no cross-modal structure aligned with the source.

\begin{proposition}
The chance-corrected \cite{Hubert1985_cc} version of the measure from eq.~\eqref{eq:basic} is
\begin{equation}\label{eq:xmd}
    \mathrm{XMD}\,(\mathcal{D}_s,\mathcal{D}_q) =\frac{\sum_{j=1}^{k}\rho_{j,s}}{\sum_{l=1}^{k}\rho_{l,s}^{2}}\sum_{{i=1}}^kw_i\left|\rho_{i,s}-\rho_{i,q}\right|,
\end{equation}
% interpretation:
% 0 for \rho_{i,s} = \rho_{i,q},
% 1 for no relationship (\rho_{i,q}=0),
% >1 for more deviation than expected under the null,
% 2 for inverse relationship (\rho_{i,s} = -\rho_{i,q})
% >2 possible when |\rho_{i,q}| >> |\rho_{i,s}| 

where a value of $0$ implies perfect similarity between $\rho_{i,s}$ and $\rho_{i,q}$, a value close to $1$ indicates that the query reflects the cross-modal correlations no better than random, and values above $1$ indicate that the query deviates more than expected by chance (worse than random adherence). Values reaching $2$ are still theoretically possible under an exact inversion $\rho_{i,q}=-\rho_{i,s}$.

We will take this more principled measure as the standard formulation of \emph{Cross-Modal Deviation (XMD)} used in the examples and experiments below.
\end{proposition}
\begin{pf}
The correction for chance is defined by \cite{Hubert1985_cc} as:
\begin{equation}
 M_{\text{CC}} = \frac{M - \mathbb{E}[M]}{\max(M) - \mathbb{E}[M]}   
\end{equation}
where $M$ is an arbitrary measure and $\mathbb{E}[M]$ denotes its expected value under an appropriate null model.
This definition is for metrics where a larger value is better. However, $\overline{\Delta\rho}_\mathrm{cca}(\mathcal{D}_s,\mathcal{D}_q)$ is a \emph{dissimilarity} measure, where the best possible observation is its `$\min$', not its `$\max$'. Moreover, because deviations are measured relative to a fixed source dataset, the relevant chance expectation is conditional on the observed source structure. Therefore, we apply a reflection and inversion of the range:
\begin{multline}
    \overline{\Delta\rho}_\mathrm{cca,CC}(\mathcal{D}_s,\mathcal{D}_q) = \\1 - \frac{\mathbb{E}\left[\overline{\Delta\rho}_\mathrm{cca}(\mathcal{D}_s,\mathcal{D}_q) \mid \mathcal{D}_s\right] - \overline{\Delta\rho}_\mathrm{cca}(\mathcal{D}_s,\mathcal{D}_q)}{\mathbb{E}\left[\overline{\Delta\rho}_\mathrm{cca}(\mathcal{D}_s,\mathcal{D}_q)\mid \mathcal{D}_s\right]-\min(\overline{\Delta\rho}_\mathrm{cca}(\mathcal{D}_s,\mathcal{D}_q))}.
\end{multline}
The reflection alone converts the \emph{dissimilarity} into \emph{similarity}, so we apply the inversion also to preserve the difference measure intuition. Because the minimum of $\overline{\Delta\rho}_\mathrm{cca}(\mathcal{D}_s,\mathcal{D}_q)$ is $0$, this expression simplifies nicely to
\begin{equation}\label{eq:rho_cc}
    \overline{\Delta\rho}_\mathrm{cca,CC}(\mathcal{D}_s,\mathcal{D}_q) = \frac{ \overline{\Delta\rho}_\mathrm{cca}(\mathcal{D}_s,\mathcal{D}_q)}{\mathbb{E}\left[\overline{\Delta\rho}_\mathrm{cca}(\mathcal{D}_s,\mathcal{D}_q)\mid \mathcal{D}_s\right]}.
\end{equation} 

Under the null hypothesis, the query dataset $\mathcal{D}_q$ is assumed to contain no cross-modal structure aligned with the source-derived projections. The source-derived projections are therefore uninformative with respect to the query data and are equivalent to selecting arbitrary projections for the query dataset. The expected value relates only to the expected value of the differences,

\begin{equation}
    \mathbb{E}\left[\overline{\Delta\rho}_\mathrm{cca}(\mathcal{D}_s,\mathcal{D}_q)\mid \mathcal{D}_s\right]=\sum_{{i=1}}^kw_i\mathbb{E}\left[\left|\rho_{i,s}-\rho_{i,q}\right|\right],
\end{equation}
since $\rho_{i,s}$ and hence $w_i$ are kept as fixed constants from the source fit. The resulting query correlations $\rho_{i,q}$ are therefore random variables with expectation zero. Approximating the null distribution of $\rho_{i,q}$ by that of an ordinary sample correlation gives,

\begin{equation}
    \mathbb{E}\bigl[|\rho_{i,s}-\rho_{i,q}|\bigr]
    \approx \rho_{i,s}, \qquad \rho_{i,q}
    \sim \mathcal{N}\left(0,\sigma_q^2 \right).
\end{equation}
Since $\rho_{i,s}$ is fixed and only components satisfying $\rho_{i,s}>\theta$ are retained, the null variability of $\rho_{i,q}$ is assumed to be small relative to the source correlation.
Inserting the expected value of the metric under chance becomes:
\begin{equation}
    \mathbb{E}\left[\overline{\Delta\rho}_\mathrm{cca}(\mathcal{D}_s,\mathcal{D}_q)\mid \mathcal{D}_s\right]
    \approx \sum_{{i=1}}^kw_i|\rho_{i,s}| =\frac{\sum_{i=1}^{k}\rho_{i,s}^{2}}{\sum_{i=1}^{k}\rho_{i,s}}.
\end{equation}
Inserting in eq.~\eqref{eq:rho_cc} yields eq.~\eqref{eq:xmd}.\qed
\end{pf}

We prefer to keep the intuition that a measure based on the difference is optimal when minimised, but understand that a similarity formulation may sometimes be preferred.
\begin{definition}
One can calculate the \emph{Cross-Modal Adherence (XMA)} as
\begin{equation}
    \mathrm{XMA}\, (\mathcal{D}_s,\mathcal{D}_q) = 1 - \mathrm{XMD}\, (\mathcal{D}_s,\mathcal{D}_q).
\end{equation}
\end{definition}

\begin{figure}
    \centering
    \includegraphics[width=\columnwidth]{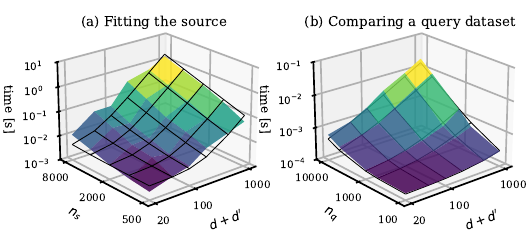}
    \caption{Runtime of XMD for $k = 1$ (median of five single-threaded runs; log scales) when (a) fitting the source and (b) comparing a query dataset against a source of $n_s = 2000$. Surfaces: measured runtime; black wireframes: the bound of Proposition~\ref{prop:complexity} fitted to the measurements.}
    \label{fig:runtime}
\end{figure}

\begin{figure*}[tbh]
    \centering
    % Double column figure
    \begin{subfigure}{0.98\textwidth}
    \caption{Cross-Modal Deviation vs. Shuffle Level.}\label{fig:xmd_shuf}
    \includegraphics[width=0.97\textwidth]{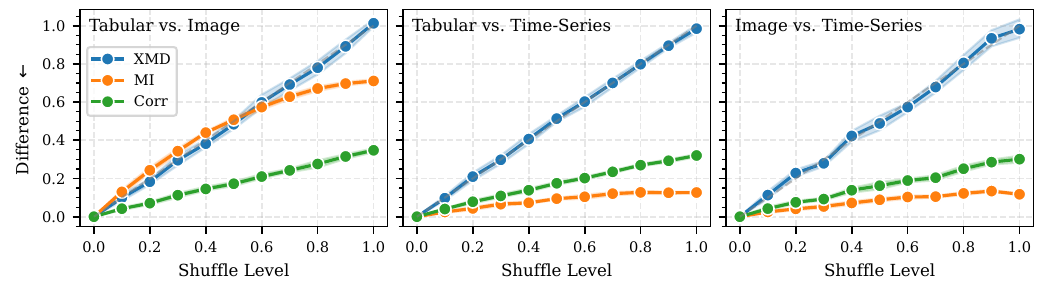}
    \end{subfigure}
    \begin{subfigure}{0.98\textwidth}
    \caption{Canonical Variate Weightings}\label{fig:xmd_weights}
    \includegraphics[width=\textwidth]{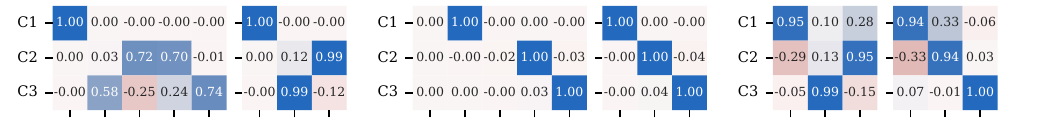}
    \end{subfigure}
    \begin{subfigure}{0.98\textwidth}
    \caption{Canonical Variate Loadings}\label{fig:xmd_loadings}
    \includegraphics[width=\textwidth]{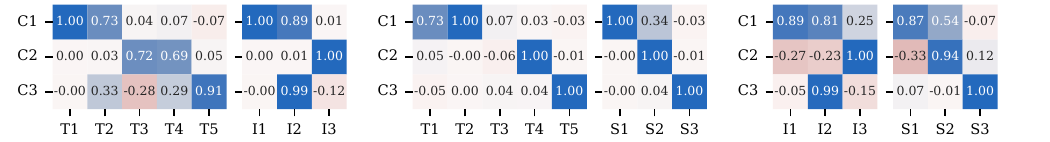}
    \end{subfigure}
    \caption{\textbf{Experiments Across Modality Pairings} The figures show how the XMD measure can capture couplings between different modalities. The dataset is the `circles and waves' dummy data. The top panel~\subref{fig:xmd_shuf} shows XMD under a gradually increased shuffle level between features from different dataset views. We also show mutual information and correlation difference as points of comparison. The experiment was repeated 10 times. Panel~\subref{fig:xmd_weights} shows the canonical weightings (coefficients of the direction vectors), which reveal explicitly how CCA calculates the canonical variates. The final panel~\subref{fig:xmd_loadings} shows the canonical loadings, which offer an important complementary view to the weights by quantifying feature correlations with the canonical variates.}
    \label{fig:xmd_pairings}
\end{figure*}

\begin{proposition}\label{prop:complexity}
    With CCA as formulated in Section~\ref{sec:cca}, computing $\mathrm{XMD}(\mathcal{D}_s,\mathcal{D}_q)$ has runtime complexity
    \begin{equation*}
        \mathcal{O}\bigl(n_s(d+d')^2 + (d+d')^3 + n_q (d+d')\bigr).
    \end{equation*}
    N.B. this runtime does not consider preprocessing and feature extraction methods, which may be applied to the data before computing the measure. 
\end{proposition}
\begin{pf}
Consider the source and query datasets $\mathcal{D}_s$ and $\mathcal{D}_q$, with views $(\mathbf{X}_s,\mathbf{Y}_s)$ and $(\mathbf{X}_q,\mathbf{Y}_q)$ of dimensions $d$ and $d'$, and observations $n_s$ and $n_q$ respectively. Computing XMD consists of fitting CCA to $\mathcal{D}_s$, projecting $\mathcal{D}_q$ onto the retained canonical directions, computing the query correlations, and evaluating eq.~\eqref{eq:xmd}.

Fitting CCA to $(\mathbf{X}_s,\mathbf{Y}_s)$ costs $\mathcal{O}(n_s(d+d')^2)$ for forming the (cross-)covariance matrices $\mathbf{\Sigma}_{xx}$, $\mathbf{\Sigma}_{yy}$ and $\mathbf{\Sigma}_{xy}$, and $\mathcal{O}((d+d')^3)$ for solving the optimisation problem in Section~\ref{sec:cca}, which involves only these matrices of size at most $(d+d')\times(d+d')$.

Projecting the query data, $\mathbf{X}_q\mathbf{A}$ and $\mathbf{Y}_q\mathbf{B}$, costs $\mathcal{O}(n_q k(d+d'))$. Each $\rho_{i,q}$ is the correlation of two vectors of length $n_q$, so the query correlations cost $\mathcal{O}(n_q)$. Hence, each additional query costs only $\mathcal{O}(n_q (d+d'))$. 

The number of canonical components $k$ is set to 1 for simplicity. $k$ affects both the fitting and the querying processes (first and third terms) linearly. 
Summing these costs and keeping the dominant terms yields the stated complexity.\qed
\end{pf}

To complement Proposition~\ref{prop:complexity}, we conducted a thorough runtime analysis and measured the runtime of fitting the source and comparing a query dataset for $k = 1$ on correlated Gaussian data, with $d+d'$ split evenly between the views, reporting the median of five runs (Figure~\ref{fig:runtime}). Fitting time grows linearly in $n_s$, and sub-quadratically in $d+d'$ over the tested range. Comparing grows approximately linearly in $n_q$ and $d+d'$ for large queries, both in agreement with the fitted bound.. Fitting the largest source ($n_s = 8000$, $d+d' = 1000$) takes under 2\,s, whereas comparing a query of $n_q = 10^4$ observations takes at most 21\,ms; since the source is fitted once, monitoring incoming data remains cheap. All runs used a single core of an AMD EPYC 9535 CPU and about 2\,GB of memory.

\begin{figure*}[t!]
    \centering
    % Double column figure
    \begin{subfigure}{0.95\textwidth}
    \caption{Projections by Shuffle Level}\label{fig:cca_proj_shuf}
        \includegraphics[width=0.95\textwidth]{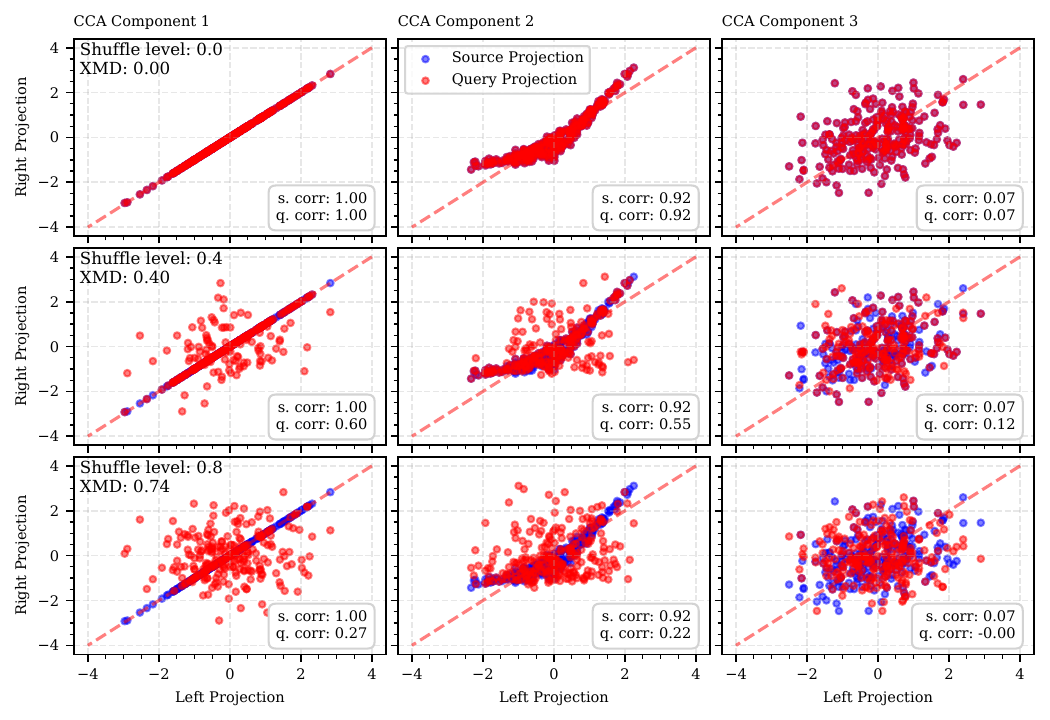}
    \end{subfigure}
    \begin{subfigure}{0.95\textwidth}
    \caption{Projections Due to Biased Subset}\label{fig:cca_proj_yell}
        \includegraphics[width=0.95\textwidth]{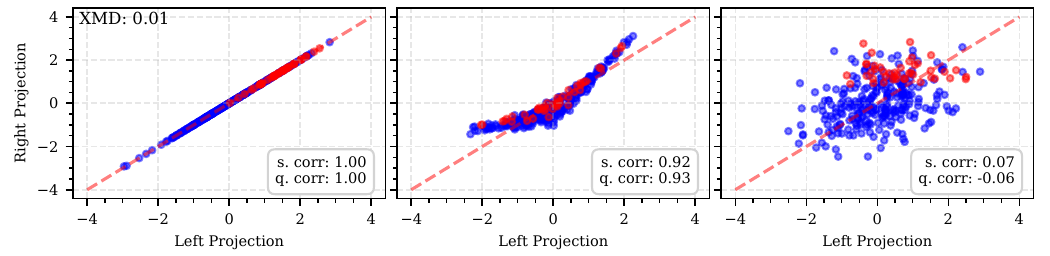}
    \end{subfigure}
    \caption{\textbf{CCA Projections Case Study} The two grids of figures show an example of source and query data canonical variates of table-image modalities from the `circles and waves' dummy dataset. In panel~\subref{fig:cca_proj_shuf}, the query data is a copy of the source data where a proportion of the tabular indices has been shuffled. This forces a deviation in the projection correlations from the correlation of the source canonical variables. Panel~\subref{fig:cca_proj_yell} shows an example where the query dataset is a biased sample (consisting of only larger yellow circles).}
    \label{fig:cca_proj}
\end{figure*}

\section{Preliminary Experiments}
Before getting into the application experiments, we cover some general empirical and practical aspects of the proposed measure. First, we show how XMD captures the ratio of mismatched indices across modalities, under both ground truth and empirically derived feature representations. In addition, we highlight how the canonical weights and loadings can be used to obtain insights into which cross-modal patterns are captured, and finally, we document how dataset size affects the proposed measure. 

The experiments presented in this section make use of a dummy dataset we constructed, \emph{Circles and Waves} (see~\ref{sec:app:data:caw}), where the cross-modal structure is known by design, and where we have access to handcrafted `ground truth' features of the image and time-series views. 

\subsection{Measuring Cross-Modal Deviation.} 
The first series of experiments measures the cross-modal deviation in a dataset against its own copy with an increasing number of indices shuffled. We show the results in Figure~\ref{fig:xmd_pairings} for table-image, table-time-series, and image-time-series modalities using the ground-truth features of the dummy dataset. As a reference, we also include measurements of empirical \emph{mutual information} and \emph{correlation} matrix differences (Frobenius norm over the cross-interactions) in these figures. The most interesting result is how closely the cross-modal deviation measure follows the shuffle level for the first two cross-modal relationships; the image-time-series pattern is less satisfying, owing perhaps to the more indirect and noisy relationship between these views. 

The results of a similar experiment are shown in Figure~\ref{fig:cca_proj_shuf}; in this figure, however, we show the canonical variates in the three components available for the tabular-image views of the dataset. In addition, we also provide the component-wise correlation values; the differences are averaged and weighted by component importance (i.e., \texttt{s. corr}) to produce the XMD value shown. The third canonical component is of much lower value ($\ll0.3$) than the others, and could arguably be discarded: A canonical correlation coefficient at $0.07$ means that the canonical variates share less than $0.07^2\simeq0.005$ of their variance; conversely, close to $99.99\%$ of the variance is completely unrelated noise. 

Continuing beyond the shuffling experiments, we experimented by drawing a biased sample from the generating function, restricting the tabular rows and images to `large yellow warm-coloured circles only'. Measuring this sample against the original yields an XMD value close to zero, suggesting that while the batch is biased, the cross-modal structure under the present ground truth features remains unchanged. The projection on the canonical directions is seen in Figure~\ref{fig:cca_proj_yell}.

\subsection{Interpretation of CCA weights and Cross-Modal Loadings}
Beyond the proposed scalar XMD value, the fitted CCA model is able to expose how the two modalities are coupled and where this coupling breaks down. This interpretation can be explored using the two complementary quantities, namely the canonical weights and the canonical loadings. 

The weights (Figure~\ref{fig:xmd_weights}) are the coefficients that CCA applies to the original features to construct each canonical variate. The magnitudes indicate how strongly each feature contributes to the given variate, identifying the main drivers of the found shared structure. Correlated input features therefore make the weights ambiguous, because the weight may be assigned arbitrarily to either member of the correlated pair. A near-zero weight then leaves open the question whether a feature is unimportant or if its contribution to the constructed variate has already been absorbed by a similar correlation. The weight directly reflects the particular parametrisation of the shared axis, rather than the full set of features correlated with it. 

Canonical loadings are able to resolve this ambiguity. The loading is the correlation between the original feature and the canonical variate (Figure~\ref{fig:xmd_loadings}); it measures the variance the feature shares with that canonical variate, independent of the weight used to construct it. For example, we know from how we build the dataset that \texttt{T1} and \texttt{T2} tabular features are closely correlated at $0.7$; however, for the canonical weights, only one of the two contributes to the canonical variate \texttt{C1}. The canonical loadings, on the other hand, expose the full correlated structure, providing clear and interpretable insights into the features that describe each canonical mode, without known underlying generative factors. 

\subsection{Feature Extraction Process}
In a realistic experimental setting, it is unreasonable to expect access to high-fidelity handcrafted ground truth features, and instead, we may rely on off-the-shelf feature extraction techniques to distil information from individual data modalities into a format we can use for the proposed cross-modal deviation measure. 

\begin{figure}[t!]
    \centering
    % Single column figure
    \begin{subfigure}{0.48\textwidth}
    \caption{Tabular vs. Image Features}\label{fig:xmd_tab_img}
        \includegraphics[width=0.99\linewidth]{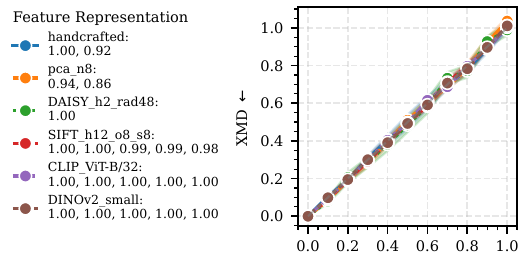}
    \end{subfigure}
    \begin{subfigure}{0.48\textwidth}
    \caption{Tabular vs. Time-Series Features}\label{fig:xmd_tab_ser}
        \includegraphics[width=0.99\linewidth]{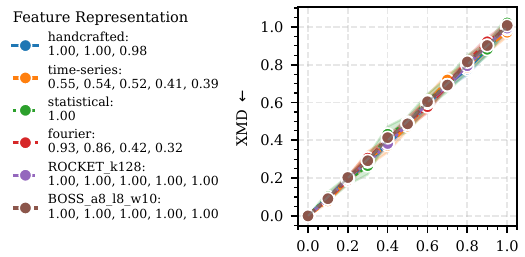}
    \end{subfigure}
    \begin{subfigure}{0.48\textwidth}
    \caption{Calibration Sweep on PBT-XL ECG Dataset}\label{fig:xmd_tab_ser_pbtxl}
        \includegraphics[width=0.99\linewidth]{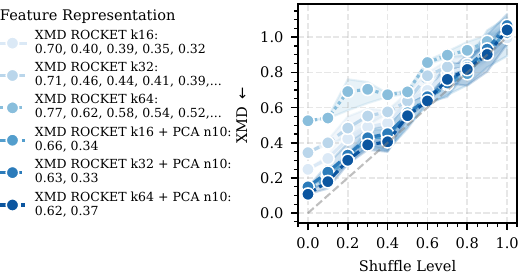}
    \end{subfigure}
    \caption{\textbf{XMD by Feature Extraction Method vs Shuffle Level.} The figures show XMD, again plotted against the shuffle level between the dummy dataset and its copy. Panel~\subref{fig:xmd_tab_img} shows XMD under different methods for extracting feature representations from the image view; similarly, \subref{fig:xmd_tab_ser} shows XMD under different feature extraction methods relevant to time-series data. Panel~\subref{fig:xmd_tab_ser_pbtxl} exemplifies how we do calibration to find suitable settings for the feature extractors on the more complex datasets. Here it is shown for one of the feature extractors used with the PTB-XL ECG dataset (\ref{sec:app:data:ptbxl}, used in the first application scenario below). The best setup here used ROCKET and PCA.}
    \label{fig:feature_extraction}
\end{figure}

\begin{figure}[tbh]
    \centering
    % Single column figure
    \begin{subfigure}{\linewidth}
        \caption{Stability at Equal Source vs. Query Size}\label{fig:stability_1}
        \includegraphics[width=\linewidth]{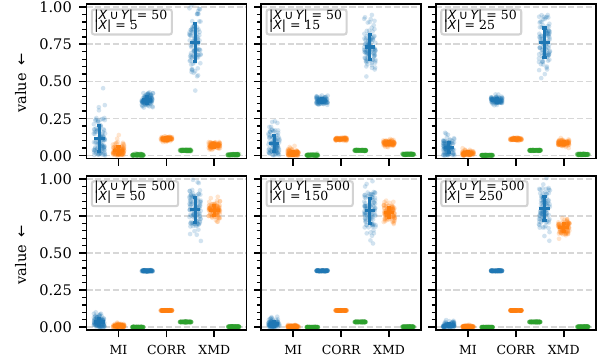}
    \end{subfigure}
    \begin{subfigure}{\linewidth}
        \centering
        \caption{Stability at Source vs. 10\% Query Size}\label{fig:stability_01}
        \includegraphics[width=\linewidth]{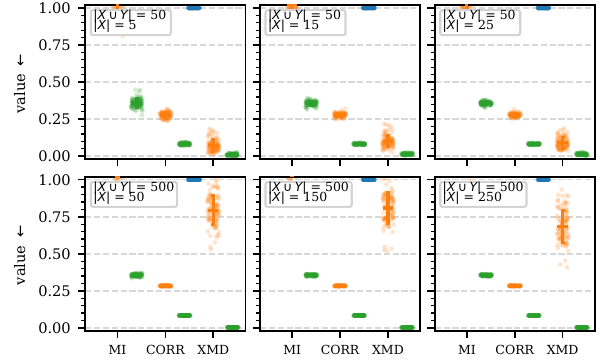}
        \includegraphics[width=0.4\linewidth]{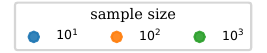}
    \end{subfigure}
    \caption{\textbf{Same Ground Truth, Different Sample Sizes.} The figure shows sample size stability experiments where XMD is measured between two datasets consisting of a number of independent, identically distributed random samples, with a varying number of total features and a varying number of features assigned to each view. \subref{fig:stability_1} is with equal sample size for source and query, whereas \subref{fig:stability_01} shows results with 10\% query set size. The error bar marks the standard deviation across 100 random draws.}
    \label{fig:stability}
\end{figure}

To assess the impact of using feature representations with XMD, we use another shuffle experiment scenario and apply different feature extraction algorithms to the images and time-series views. For the images, we apply PCA, DAISY~\cite{Tola2010_daisy}, and SIFT~\cite{Lowe1999_sift} as representatives of statistical and algorithmic solutions and CLIP~\cite{Radford2021_clip} and DINOv2-small~\cite{Oquab2024_dino} as two deep learning methods. Figure~\ref{fig:xmd_tab_img} shows the results and demonstrates that all methods recover representations as dependable as the handcrafted features. For the time series view, we employ some well-established time series feature extraction methods: BOSS~\cite{Schafer2015_boss} and ROCKET~\cite{Dempster2020_rocket}, a dictionary-based and a random kernel technique, respectively. We also perform a Fourier transform to use the frequency magnitudes as features, and we extract a basic set of statistical features as an additional baseline. The results are presented in Figure~\ref{fig:xmd_tab_ser}. 

For the methods which have tunable parameters, we conduct sweeps of these parameters. On the \emph{Circles and Waves} dataset, all of the methods tried seem capable of finding representations that can match the high-fidelity handcrafted features in performance, on most settings of the feature extraction methods; however, for the more realistic and complex datasets, careful parameter tuning was necessary, and we used these kinds of shuffling experiments as a calibration case with held-out data (see e.g., Figure~\ref{fig:xmd_tab_ser_pbtxl}). In addition, we found that it was sometimes beneficial to chain together feature extractors. For example, on the panel mentioned just before, we found that using ROCKET followed by PCA improved the reliability, especially on the low shuffle level regime. Additional details of these explorations are provided in the supplementary material, namely parameter sweeps and calibration runs.

\subsection{Sample Size Stability}
With the measurement and feature extraction models already covered, a remaining reasonable concern for empirical properties of XMD pertains to its sample size stability. Many measures based on correlation properties suffer significantly in low-instance or sparse high-dimensional regimes~\cite[cf.][]{Rajabinasab2025_pca}, so it is natural to ask how XMD behaves for varying numbers of instances, features, and feature balance.  

For this experiment, we make use of random correlated dummy data, where we can seamlessly control the number of generated samples and the number of features. We conduct experiments with sample sizes for source and query data $N \in \{10,100,100\}$, relative size of the query data at $q_\% \in \{1.0, 0.5, 0.1\}$, total number of features $m~\in~\{50,250,500,750\}$, and allotment of features to the left view according to $X_\% \in \{0.1,0.2,\dots, 0.5\}$. For each experiment, we draw a source and query dataset from the same distribution; we measure XMD and, for reference, the discrepancies in mutual information and correlation matrix estimation. We would expect the resulting measures to be close to zero. For each combination of parameters, the experiment is repeated $100$ times.

In Figure~\ref{fig:stability}, we provide a focused overview of the results (showing feature numbers $50$ and $500$, three choices for the left-view allotment, and a comparison between full- and 10\%-sized query sets). Here, it can be seen that XMD severely underperforms on the $10$ sample trials, but becomes increasingly dependable as the number of samples increases. For higher numbers of features, more samples are required to attain stability, but it is generally still achievable. The effect of the balance between allotment of features in the two views is much less remarkable than the sample size effect. The comparison between Figure~\ref{fig:stability_1} and Figure~\ref{fig:stability_01} shows a key insight into the behaviour of XMD: beyond the $10^1$ size, as long as the source data has a sufficient size to model the cross-modal patterns reliably, the metric can do with a much smaller query set size. 

The results for the other combinations of parameters are provided with the experiment supplement.

\begin{figure*}[tb]
    \centering
    % Double column figure
    \includegraphics[width=\linewidth]{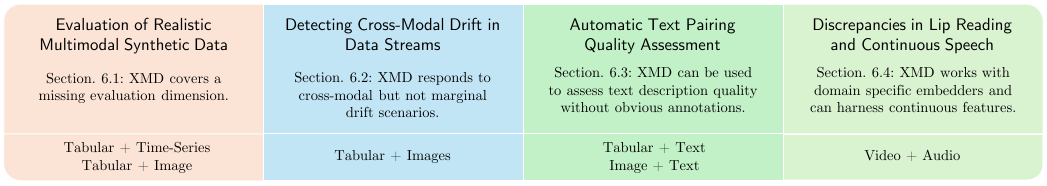}
    \caption{\textbf{Overview of the experiments.} We study XMD under four different experimental settings.}
    \label{fig:exp_over}
\end{figure*}

\section{Example Applications}\label{sec:application}
In this section, we demonstrate the efficacy of the proposed cross-modal coherence measure through multiple use cases. Our central claim is that XMD in some of these domains fills a gap in the literature, while in others XMD offers new and valuable insights. We explicitly note that the applications covered range in both depth and rigour, and should be understood as a proof of concept that serves to illustrate possibilities, rather than a claim of superiority over other measures.  

We cover four experiment settings that expose different modality pairings and use cases (see Figure~\ref{fig:exp_over} for an overview). In addition to showing that XMD can be used to provide insights into real-world multimodal inter-dataset problems, the examples also explore variant solutions and properties of XMD, for example, reflecting on the invariance properties, interpretable loadings, investigating a sample-wise measure based on residual distance, and experimenting with temporal embedders on video data. 

We make the implementation, all experiments, and results available in the GitHub repository:
\begin{center}
    \small
    \url{https://github.com/notna07/crossmodal-deviation}.
\end{center}

\subsection{Evaluation of Realistic Multimodal Synthetic Data}
Synthetic data generation has emerged as an important field in data engineering, as a method for dataset oversampling, dataset augmentation, or for protecting privacy when processing sensitive microdata across applied domains~\cite{Yoon2020}. One major roadblock to the proliferation of multimodal synthetic data generation research is the lack of evaluation measures that assess whether the synthetic data not only perfectly cover the constituent modality distributions but also correctly model the cross-modal relationships.  

In this application example, we will demonstrate how XMD can be used in the evaluation of realistic multimodal synthetic data. We provide two cases: tabular-time-series and tabular-image modality pairings. 

\begin{figure*}[tbh]
    \centering
    % Double column figure
    \begin{subfigure}{0.43\linewidth}
        \caption{Real and Synthetic ECG Data}\label{fig:ecgs}
        \includegraphics[width=0.99\linewidth]{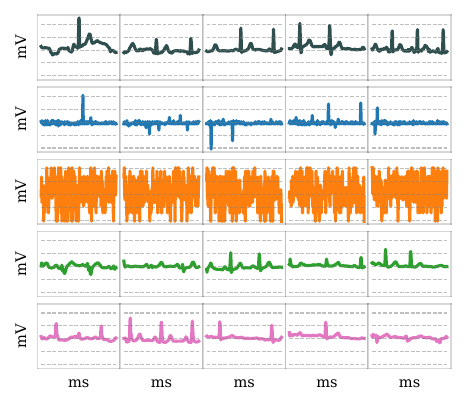}
    \end{subfigure}
    \begin{subfigure}{0.56\linewidth}
        \caption{Evaluation on Tabular-Time-Series Synthetic Datasets}\label{fig:syn_eval_ts}
        \includegraphics[width=0.99\linewidth]{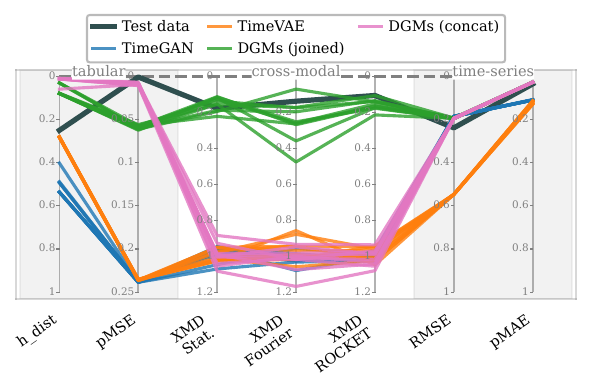}
    \end{subfigure}
    \begin{subfigure}{0.43\linewidth}
        \caption{Real and Synthetic Face Images}\label{fig:utk_syn}
        \includegraphics[width=0.99\linewidth]{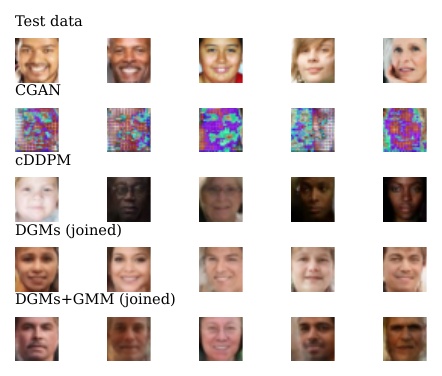}
    \end{subfigure}
    \begin{subfigure}{0.56\linewidth}
        \caption{Evaluation on Tabular-Image Synthetic Datasets}\label{fig:syn_eval_img}
        \includegraphics[width=0.99\linewidth]{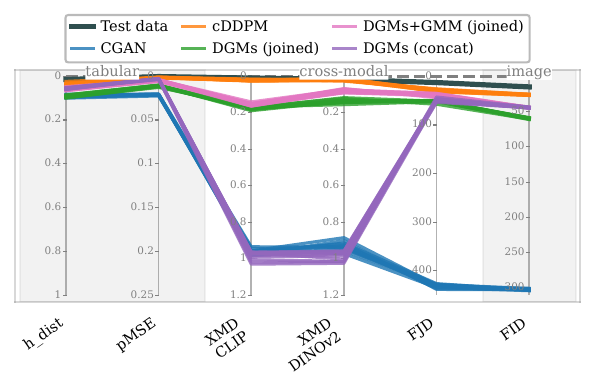}
    \end{subfigure}
    \caption{\textbf{Synthetic Data Evaluation Results.} Panel~\subref{fig:ecgs} shows examples of real and generated ECG leads of the PTB-XL dataset. The parallel plot to the right (\subref{fig:syn_eval_ts}) shows the full overview of evaluation measures grouped into tabular, cross-modal, and time-series evaluation. Multiple lines shown denote 10 repeated samplings from the model. All included measures need to be minimised. N.B. reversed y-axis and separate scales. Similarly, panel~\subref{fig:utk_syn} shows real and generated images of faces based on the UTKFace dataset, and panel~\subref{fig:syn_eval_img} shows the evaluations across tabular, cross-modal, and image modalities.}
    \label{fig:sdg_mm}
\end{figure*}

\subsubsection{Synthetic Patient and ECG Data}
The first experiment is with tabular-time-series data; in this scenario, we attempt to model a small subset of the PTB-XL electrocardiography (ECG) dataset~\cite{Wagner2020_ptbxl}, consisting of 1610 metadata records (demographic and SCP codes) and ECG raw signal data from real patients (for more details on the dataset, see Appendix~\ref{sec:app:data:ptbxl}), using generative models.

\paragraph{Setup}
We~employ conditional TimeGAN~\cite{Yoon2019_timegan}, TimeVAE~\cite{Desai2021_timevae}, and we implement Disjoint Generative Models (DGMs; \cite{Lautrup2026_dgms}) as an additional comparison. The DGM uses a generic gated recurrent neural network-based autoencoder to generate the time-series modality, neural spline flows~\cite{Durkan2019} for tabular generation, and a joint classification model for candidate validation. We also collect the DGM concatenation results to illustrate the effect of high-quality marginals but poor cross-modal adherence. We sample 10 synthetic datasets from each model. 

The evaluation encompasses standard metrics from tabular (Hellinger distance and propensity MSE) and time-series (RMSE and predictive MAE) synthetic data evaluation (see e.g.,~\cite{Lautrup2026_dgms, Yoon2019_timegan}), as well as XMD based on statistical, Fourier, and ROCKET time-series features.

\paragraph{Analysis}
The results are presented in Figure~\ref{fig:ecgs} and \ref{fig:syn_eval_ts}, where some generated time-series sequences are shown alongside the evaluation results measured over repeated samplings from each generative model setup. The evaluation reveals that the conditional models generally perform very poorly, particularly at recovering the cross-modal relationships as described by the extracted features. We ran both models using the Synthcity implementation~\cite{Qian2023_synthcity}, and they stopped early after training for a long time. We tried to improve results by re-running a couple of times, but we could not achieve better results than those shown.

On the other hand, the DGMs train and perform better in evaluation. Both `DGMs (joined)' and  `DGMs (concat)' do well on the single modality metrics, and reach performance very close to that on held-out test data. In practice, `DGMs (concat)' comes a little closer than the joined variant, revealing perhaps a slight bias in the validation model that moderates which samples look more permissible. However, on the cross-modal measures, `DGMs (joined)' greatly outperform all other models, which all do about as well as randomly joined pairs. 

\subsubsection{Synthetic Image and Demographic Data}
The second experiment focuses on the tabular-image modality, using the UTKFace Large Scale Face Dataset (see Appendix~\ref{sec:app:data:utk}) with age, gender, and ethnicity as the tabular view and square portraits as the image view.

\paragraph{Setup}
For this example, we use a conditional GAN system~(sc.,~\cite{Qian2023_synthcity}), a generic conditional denoising diffusion probabilistic model~(s.a., \cite{Ho2020}), and again a DGM system similar to the one before, but with an image generative model (simple autoencoder with ResNet blocks) and a tabular-image level candidate validator. In addition to the plain generate-and-validate workflow, we also added a variant of the sampling in the image model that uses a Gaussian prior.

In our literature review, we encountered the generalisation of FID, FJD \citep{DeVries2019_fjd}, which measures generated-image quality while also accounting for conditioning. We include FJD in our analysis as another cross-modal measure in addition to XMD, which here is based on CLIP and DINOv2 image features processed with PCA. Beyond that, we also evaluate Hellinger distance and propensity MSE for the tabular dimensions; for the image dimension, we use the standard FID. 

\paragraph{Analysis}
The results are presented in Figure~\ref{fig:utk_syn} and \ref{fig:syn_eval_img}, in a similar structure to the above. The model accessed through Synthcity again proves the weakest of the bunch, seemingly having issues with checker-patterning and odd colouration regardless of the training settings we used. While the tabular element is passable, the severity of the image malfunction means that both image quality and cross-modal metrics show quite subpar scores. On the other hand, the generic conditional diffusion model steals the show, with near-perfect performance across the board, despite some lighting artefacts in the generated image samples. The two joined DGM examples perform well, with the Gaussian prior sampling version coming out on top.

Curiously, FJD ranks the randomly concatenated DGM datasets above some of the joined ones in some of the trials. Though these scores are generally favourable for all of the datasets save for cGAN, the discrepancy between XMD and FJD is still worth noting. One explanation might come from the formulation of FJD: since the tabular embedding is of much lower dimensionality than the embedding from the InceptionV3 model, when concatenating them and measuring the inter-dataset average difference, the relative signal of the tabular embedding may have less weight than higher image similarity. It is also worth mentioning that FJD in the original paper (\cite{DeVries2019_fjd}) is pitched as a global quality metric rather than as a measure of only cross-modal quality; within that sensibility, it is perhaps meaningful that `DGMs (joined)' has a few points deducted on the overall quality for compromising on performance for the individual modality metrics. XMD tells another story: that `DGMs (concat)' is quite far from preserving the cross-modal patterns, which we can only agree with given its construction.

\begin{figure*}[p]
  \centering
  % Double column figure (full page)
  \begin{subcaptionblock}{\textwidth}
        \phantomcaption\label{fig:grup_a}
         \phantomcaption\label{fig:grup_b}
        \includegraphics[width=\textwidth]{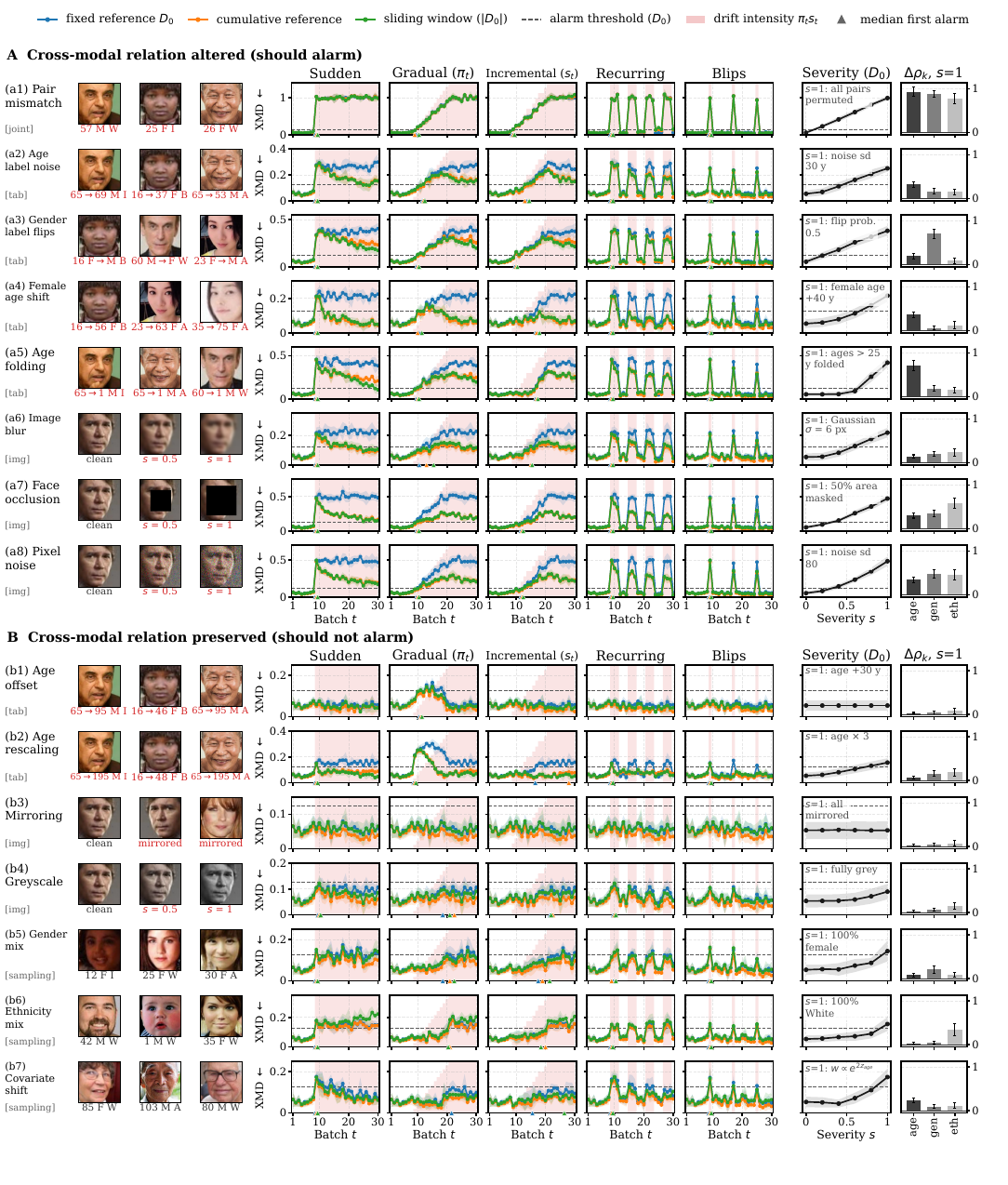}
  \end{subcaptionblock}
  \caption{\textbf{XMD under fifteen drift mechanisms (rows) and five temporal patterns.} \emph{Group~A} alters the relation between the tabular and the image view; \emph{Group~B} preserves it. Left: samples at full severity with their tabular record (age, gender, ethnicity), red where it differs from the original. Middle: XMD per batch against the fixed reference $D_0$, the cumulative reference and a sliding window (mean $\pm$ standard deviation over five repetitions); shaded: drift intensity $\pi_t s_t$; dashed: alarm threshold of $D_0$ (mean plus three standard deviations of XMD on a drift-free stream); triangles: median first alarm. Right: XMD against $D_0$ as a function of the severity $s$, and the drop $\Delta\rho_k$ of the canonical correlations at $s=1$ for the components dominated by age, gender and ethnicity.}
  \label{fig:drift_overview}
\end{figure*}

\subsection{Cross-Modal Drift in Data Streams}\label{sec:drift}
Drift awareness is an important topic in the field of online learning where the learning task is carried out on streaming data. Streaming data arrive as ordered, potentially unbounded sequences whose distribution evolves over time~\cite{Lu2023, Gama2014_drift}, and are frequently multimodal. For a monitor that compares modalities, drift falls into two classes: drift that alters the relation between the views, that is, the conditional distribution $P(\text{tab}\mid\text{img})$, and drift that changes the marginal distribution of one or both views while leaving their relation intact. The proposed measure, XMD, would arguably, by design, respond to the first class and ignore the second. The following experiment tests this using again the UTKFace Large Scale Face Dataset (ref. see Appendix~\ref{sec:app:data:utk}).

\paragraph{Setup}
The experiment is carried out in the following way: a reference `database' $D_0$ of $3000$ samples is drawn uniformly from the dataset, and $30$ batches $B_t$ of $100$ samples are scored with XMD as they arrive. For XMD, we use the DINOv2 embeddings on the image modality, and take at most ten canonical components with a correlation cut-off of $0.3$; on $D_0$ it retains three components with $\rho \approx 0.93$, $0.87$ and $0.80$, dominated by age, gender and ethnicity, respectively, with largest loadings between $0.81$ and $0.94$.
% The reference fit is well calibrated: on $1000$ held-out pairs, XMD grows linearly with the shuffle level from $0.06$ to $1.00$. 

Each scenario pairs a drift mechanism of severity $s \in [0,1]$ with a temporal pattern. \emph{Group~A} contains eight mechanisms that alter the relation: mismatched pairs (a share $s$ of the records permuted within the batch), Gaussian noise on age (standard deviation $30s$ years), gender flips (probability $s/2$), an age offset restricted to female samples ($+40s$ years), a non-monotone folding of age (ages above $116-91s$ reflected about this value), and three image degradations, namely Gaussian blur, a central occlusion, and pixel noise. \emph{Group~B} contains seven mechanisms that preserve the relation: an age offset ($+30s$ years), an age rescaling (factor $1+2s$), mirroring, greyscale conversion, and three population shifts that draw the drifted samples from a subpopulation without modifying them, raising the share of `female' or of `White' samples to $100\%$ at $s=1$ or tilting the age distribution towards older samples (weights $\propto \exp{2s z_{\mathrm{age}}}$). Drift starts at $t=9$ and follows one of five patterns (as defined by~\cite{Gama2014_drift}): sudden; gradual, in which the share $\pi_t$ of drifted samples grows from $1/13$ to $1$ at $t=21$ with $s=1$; incremental, in which all samples are drifted and $s_t$ grows to $1$ at $t=21$; recurring, with drift in three of every six batches; and blips at $t=9$, $17$ and $25$. Every stream is scored against three references: the fixed $D_0$, the cumulative database $D_0 \cup B_1 \cup \dots \cup B_{t-1}$, and a sliding window of the latest $3000$ samples. We consider that an alarm should be raised when XMD exceeds the mean XMD signal plus three standard deviations of an undisturbed stream. A severity sweep against $D_0$ ($s \in \{0, 0.2, \dots, 1\}$, four batches per level) yields a response curve per mechanism, and $\Delta\rho_k = \rho_{k,s} - \rho_{k,q}$ at $s=1$ identifies the affected components. 

All results are averaged over five repetitions with independent $D_0$. On drift-free streams, XMD stays at $0.06 \pm 0.02$, giving alarm thresholds between $0.11$ and $0.13$; before the onset, a single alarm occurred in $40$ batches under the cumulative reference and none under the other two.

\paragraph{Analysis}
Figure~\ref{fig:drift_overview}. All mechanisms of \emph{Group~A} raise XMD above the threshold (Figure~\ref{fig:grup_a}). Against $D_0$, they are detected in every repetition and under every temporal pattern, with a mean detection rate over drifted batches of $0.94$. At full severity, the response orders the mechanisms by how much of the cross-modal structure they remove: pair mismatch reaches $0.99$, pixel noise and occlusion $0.49$ and $0.47$, age folding $0.42$, gender flips $0.38$, age noise $0.25$, and blur and the female age shift $0.22$. The component differences locate the damage. Gender flips affect almost only the gender component ($\Delta\rho_2 = 0.70$, at most $0.20$ elsewhere), the age mechanisms mainly the age component (folding $0.71$, female age shift $0.36$, noise $0.33$), and pair mismatch all three ($0.77$ to $0.93$. In contrast, the image degradations act on all components, with occlusion acting most strongly on the ethnicity component ($0.59$). Sudden drift, recurring drift, and blips are flagged at the first drifted batch for every mechanism of \emph{Group~A}, and gradual drift within at most three batches. Under incremental drift, the delay follows the severity curves: pair mismatch, gender flips, occlusion, and pixel noise raise an alarm once $s$ reaches $0.1$ to $0.3$, and age noise, blur, age folding, and the female age shift once it reaches $0.5$ to $0.7$.

The reference policy determines how long sustained drift remains visible. Against $D_0$, XMD stays elevated for as long as the drift lasts, whereas the cumulative and sliding references absorb the drifted batches, so XMD decays toward the threshold as the new concept enters the reference; all policies still detect recurring drift and blips. Late in the sudden streams ($t \geq 21$), XMD for occlusion falls from $0.50$ against $D_0$ to $0.18$ against both adaptive references, and for the female age shift from $0.21$ to $0.05$ and $0.06$, below the threshold. Pair mismatch is the exception and stays at $1.0$ under all references, since a fully permuted batch shows no cross-modal correlation. Averaged over \emph{Group~A}, the detection rate is $0.94$ for the fixed, $0.84$ for the cumulative and $0.80$ for the sliding reference. The fixed reference therefore suits monitoring against a validated state, and the adaptive references suit tracking a stream that is allowed to evolve.

\emph{Group~B} (Figure~\ref{fig:grup_b}) confirms the invariances of the XMD, as inherited from CCA. Mirroring and the age offset leave the measure at its drift-free level at every severity ($0.05$ at $s=1$), and greyscale raises it only to $0.09$, below the threshold. Rescaling age is not exactly invariant, since age enters the canonical variates with gender and ethnicity, and its relative weight changes; at $s=1$, XMD reaches $0.16$ against $D_0$, and $85\%$ of the drifted batches detect the sudden rescaling, whereas the adaptive references absorb it. A gradual offset on rescaling produces a transient rise that peaks when a batch mixes both codings of age ($0.17$ at a drifted share of $0.54$ for the offset, $0.30$ at $0.38$ for the rescaling) and vanishes once the whole batch is affected: a consistently perturbed batch preserves the relation, whereas a batch that mixes two codings of the same attribute does not. The population shifts (b5-7) remain below the threshold up to $s=0.8$ and reach $0.14$ to $0.17$ only when the batch consists of a single gender, of `White' samples only, or is strongly tilted towards older ages, with $\Delta\rho_k$ concentrated on the component of the shifted attribute (gender $0.21$, ethnicity $0.35$, age $0.24$). This is range restriction: a batch without variance along a canonical direction cannot reproduce the corresponding correlation, so XMD reports that the batch no longer exhibits the reference structure although no individual pair is wrong. Moderate prevalence shifts therefore pass, while a batch drawn from a single subpopulation is reported as structurally different from the reference, which should be considered when interpreting an alarm.

\begin{table*}[tbh]
    % Double column table
    \caption{\textbf{Text Annotation Consistency Measures.} The table shows evaluation results of the XMD measures for text-tabular and text-image modalities, together with caption consistency metrics (text-image modality only), for actual and LLM-generated free text off the `PetFinder.my' dataset. We mark the best measurement within each section in bold. *Embedding included.}\label{tab:pet_res}
    \begin{center}
    \begin{tabular}{lcccccc}
        \toprule
        & & \multicolumn{2}{c}{XMD} & \multicolumn{3}{c}{Caption consistency metrics} \\
        \cmidrule(r){3-4}\cmidrule(r){5-7}
        Scenario &  \# params. & (text-tab) $\downarrow$ & (text-img) $\downarrow$ & BLEU-4 $\uparrow$ & CIDEr $\uparrow$ & CLIPScore $\uparrow$ \\
        \midrule
        True texts  & - & \textbf{0.021} & \textbf{0.013} & \textbf{1.0} & \textbf{9.9} & \textbf{0.66} \\
        True texts (shuffled)  & - & 0.97 & 0.67 & 0.0039 & 0.0080 & 0.57 \\
        \midrule
        \href{https://huggingface.co/danish-foundation-models/DFM-Mimir}{DFM-Mimir} & 1B & 0.53 & 0.31 & 0.0050 & 0.0058 & 0.59 \\ 
        \href{https://huggingface.co/google/gemma-4-E2B-it}{Gemma 4 E2B} & 5.1B* & 0.42 & 0.27 & 0.0050 & \textbf{0.015} & \textbf{0.63} \\
        \href{https://huggingface.co/meta-llama/Llama-2-7b-chat-hf}{LLama2 7B} & 7B & 0.40 & 0.25 & 0.0063 & 0.0086 & 0.60 \\
        \href{https://huggingface.co/mistralai/Mistral-7B-Instruct-v0.3}{Mistral 7B Inst. v0.3} & 7B & 0.39 & \textbf{0.21} & 0.0056 & 0.0071 & 0.60 \\
        \href{https://huggingface.co/Qwen/Qwen3-8B}{Qwen3 8B} & 8.2B & 0.44 & 0.27 & 0.0061 & 0.011 & 0.60 \\
        \href{https://huggingface.co/Qwen/Qwen3-14B}{Qwen3 14B} & 14.8B & 0.42 & 0.28 & \textbf{0.0075} & 0.014 & 0.61 \\
        \href{https://huggingface.co/Qwen/Qwen3-32B}{Qwen3 32B} & 32.8B & \textbf{0.36} & 0.24 & 0.0063 & 0.011 & 0.61 \\
        \midrule
        \href{https://huggingface.co/Qwen/Qwen3-VL-2B-Instruct}{Qwen3 VL 2B Inst.} & 2B & \textbf{0.24} & \textbf{0.17} & \textbf{0.0000} & \textbf{0.0070} & \textbf{0.76} \\
        \bottomrule
    \end{tabular}
    \end{center}
\end{table*}

\subsection{Text Pairing Quality Assessment}
The most common form of cross-modal quality assessment we encountered in the related works is image-caption quality assessment. For this application, joint embeddings such as BLEU, CIDEr, and CLIP with \texttt{CLIPScore} have been reasonably successful~(cf. \cite{Hessel2021_clipscore, Chen2015_ms_coco}). However, free text data is collected for many reasons, and while it may correlate well with other gathered data modalities, it might not be a direct description of image motifs. 

In the following case study, we explore how XMD can be used to provide insights into both text-tabular and text-image pairings of free text data. The scenario compares various artificially generated proxies for the free text data to a reference set with actual texts made by humans. 

\paragraph{Setup}
We work with the `PetFinder.my' dataset, which contains tabular characteristics, images, and text data descriptions for pets posted for adoption in Malaysia. Additional details on the dataset are provided in \ref{sec:app:data:pets}. In our experiment, we retrieved 5000 complete records, using 4000 as the \emph{reference set} and the remaining 1000 as the basis for the \emph{annotation experiments}, for which we create multiple sets of free-text elements. 

We develop a systematic prompt assembly methodology (elaborated in \ref{sec:app:prompts}) for building prompts conditioned on the tabular records. These prompts are submitted to an array of language models (as seen in Table~\ref{tab:pet_res}) for inference. We include models of various families, and for \emph{Qwen 3}~\cite{qwen3technicalreport} also multiple sizes. We also employ a vision-language variant of \emph{Qwen} as an additional comparison; this model is shown only the images alongside a rudimentary captioning prompt.

We evaluate the true and the generated text-tabular and text-image pairings with XMD based on the CLIP~\cite{Radford2021_clip} (ViT-B/32) text and image embeddings together with a generic tabular preprocessor. For points of comparison, we also evaluate \texttt{CLIPScore} using the official implementation~\cite{Hessel2021_clipscore}, which employs Microsoft COCO Caption~\cite{Chen2015_ms_coco} to provide BLEU and CIDEr scores.

\paragraph{Analysis}
The results of the experiments are arrayed in Table~\ref{tab:pet_res}. Here we show measurements of XMD of the text-tabular and text-image qualities, as well as the third-party measures, across baseline (true) and artificially generated text datasets. According to XMD, none of the generated datasets manages to capture the cross-modal patterns of the reference population fully. For the images, they do come closer, but in this regard, we note that despite a good calibration, the shuffled datasets land at around $0.67$, indicating that even random pairings obtain some base level of acceptability (accidentally correct-ish matches).  

Both BLEU and CIDEr use the true texts for computing relative scores (why the score is only accepting of these), but seemingly nothing comes anywhere close as judged by these two measures. \texttt{CLIPScore}, on the other hand, does not make use of the true texts or a reference set, but in turn places many of the generated texts quite close to the true texts in the measured quality (and indeed also the shuffled true texts).

In the last section of the table, we show results for the generated image descriptions; curiously, these outperform all other generated texts on XMD and \texttt{CLIPScore}. For \texttt{CLIPScore}, the improvement, which surpasses even the true texts, makes perfect sense, as \texttt{CLIPScore} measures caption quality and not general text-image pairing quality. For XMD, a possible explanation could be that CCA still, to some extent, leverages the direct links between tabular/image and text, and uses these more blatantly correlated properties in the projections (we are using textual embeddings based on CLIP after all); direct mentions of these features could in principle yield a stronger signal than having them hidden in a longer adoption notice. Only looking for the important keywords, and ignoring other random bits of information, could in principle also explain why we can have accidental correct matches in the random shuffling. 

\subsubsection{Individual pair scores}
While working on this experiment, we came up with the idea of measuring the residual distances of items in the CCA projection spaces to the diagonal (as in points on Figure~\ref{fig:cca_proj}; averaging across multiple components). This, we thought, could be used as a rudimentary sample-wise measure, since items farther from this diagonal line are those responsible for muddying the correlation pattern. \texttt{CLIPScore}, which we use above, also exists in a sample-wise version; this is why we decided to add this as a more exploratory experiment in this section. 

We measure pairwise for the 1000 experiment samples, over tabular-text and image-text for XMD and image-text for \texttt{CLIPScore}. We measure with the true free text pairs, the shuffled pairs, and, as an additional experiment, we randomly pair each image with some out-of-distribution text (movie plot summaries, see \ref{sec:app:data:movie}). 

\begin{figure}[tbh]
    \centering
    % Single column figure
    \includegraphics[width=\linewidth]{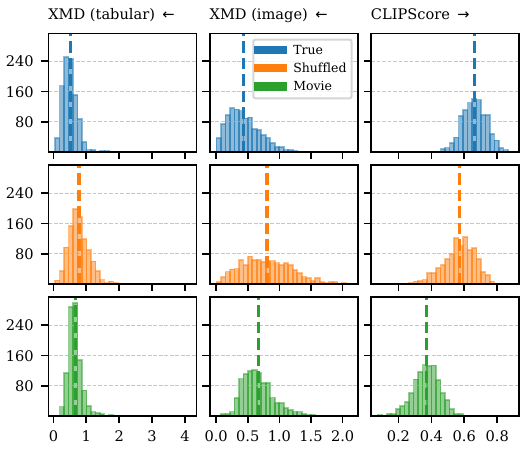}
    \caption{\textbf{Histogram Comparison of Sample-wise Measures.} The figure summarises the results of the experiments conducted on correctly matched, shuffled, and out-of-distribution data. Both of the XMD categories measure the sample-wise residual distance, whereas \texttt{CLIPScore} shows just the non-aggregated version. The dotted line signifies the population mean.}
    \label{fig:sample_wise}
\end{figure}

Figure~\ref{fig:sample_wise} shows the aggregated results as a histogram. In the supplementary material, we draw out some image-text pairs from the top and bottom of the distributions. Aside from the out-of-distribution movie plots, the rest largely makes sense. Good scores on the shuffled data stem from examples that accidentally end up looking right, and bad scores are cat images being paired with dog descriptions. For the correctly matched data, the bad scores stem from images with edits, artefacts, or where the animal is not shown, or in cases where the text is poorly written (or survived our filter and is still partly in Malaysian).\\

Taken together, the two experiments presented above show that XMD can be applied to complex text data scenarios, including those where the text is not directly descriptive of an image or tabular features.

\subsection{Lip Reading and Continuous Speech}
Having documented the effectiveness of our approach across other modalities, we now venture onto seemingly less stable ground: multimodal audio-video data. Audio-visual data exist in many forms, some with more obvious sound-image couplings than others; in particular, video recordings of speech contain correlated audio and visual information, and provide a strong signal for speech representation learning from the acoustic representation of the utterance and of the speaker's lip movements and facial expressions~\cite{Shi2022_avhubert}. 

At the same time, the proliferation of malicious synthetic media, particularly deepfake videos, causes substantial individual and societal challenges, making deepfake detection an important challenge for multimedia authenticity~\cite{Lundberg2025_deepfakes, Su2027}.

In this experimental series, we first investigate whether audio and video can be treated on equal footing with the modalities considered so far, using lip-reading data as a test case. We then take this a step further by exploring continuous speech in a low-data regime using contextual, frame-by-frame video embeddings, and demonstrate that XMD can be used to detect deepfake content.  

\paragraph{Setup}
For the first experiment, we make use of data from the GRID audiovisual sentence corpus (\ref{sec:app:data:grid}). We download 200 video-audio pairs from two speakers (\texttt{s1} and \texttt{s2}), and apply landmark search using \texttt{dlib} and \texttt{opencv} to locate the mouth region of interest in each of the clips. We also convert full-colour footage to greyscale. 

For XMD, we use AV-HuBERT~\cite{Shi2022_avhubert} and PCA to embed both audio and video modalities (separately in this case). AV-HuBERT is a transformer-based audio-visual speech model that uses attention to produce one contextual embedding for every video frame. We use a checkpoint fine-tuned for speech, and collapse the representations down to one embedding vector per sample per data modality by taking the average. We add an extra PCA step to reduce overfitting and improve calibration. 

The experiments draw a 70\% sized population of speaker 1 and speaker 2 samples to use for fitting XMD, and the remainder is used in tests involving shuffles, reversal, and incorrect speaker matching\footnote{Unfortunately, there were no examples of speakers speaking the same utterances, so we could not test those kinds of mismatches.}. 

\paragraph{Analysis}
Table~\ref{tab:grid} shows how we measure both the speaker test data corpora individually manipulated and together, with all combinations of manipulations applied to one or both speakers. We see that under no manipulations (matched), the measurements are relatively low, while under many of the manipulations the story changes and, in places, is surprising. For example, when the data from both speakers are combined, the shuffling experiments land at $0.28(2)$, $0.50(3)$, and $0.74(2)$ for the two single-speaker and both-speaker shuffle cases, respectively. It is curious that the levels differ for the two individual speakers, but also that the combined level is so close to the sum of the individual levels (also note that the speakers are only shuffled among themselves in these experiments). 

The difference, however, points to some systematic issue with how CCA picks up on the representations for each speaker. Logically, when presented with two different types of samples and not told explicitly to weigh them equally, the optimisation will focus first on capturing the strongest patterns it can observe. If we had included more data from a more diverse group of seekers, the captured patterns might have turned out to be more general. However, this is not the whole story, as the single-speaker experiments perform more as expected on the shuffling and swapping of the audio with the other speaker.

\begin{table}[]
    \centering
    % Single column table
    \caption{\textbf{Hold-Out Manipulations on GRID Lip-Reading Data.} The table shows results of manipulations on the held-out samples of the GRID data. The table shows manipulations on each of the speakers we use separately, and joined together in various combinations of manipulated and non-manipulated (the one denoted in brackets is manipulated). The numbers for shuffling and swapping are 10x repetitions, with the standard deviation of the last digit marked in parentheses.}
    \label{tab:grid}
    \small
    \begin{tabular}{rccccc}
         & \multicolumn{2}{l}{single speaker} & \multicolumn{2}{l}{both speakers} \\
        \cmidrule(l){2-3} \cmidrule(l){4-6}
        condition & [s1] & [s2] & [s1] & [s2] & [s1+s2] \\
        \midrule
        matched & 0.11 & 0.13 & 0.046 & 0.046 & 0.046 \\
        shuffled & 1.04(9) & 1.01(8) & 0.28(2) & 0.50(3) & 0.74(2) \\
        reversed & 0.26 & 0.36 & 0.17 & 0.18 & 0.22 \\
        swapped & 0.99(9) & 1.01(10) & 0.56(2) & 0.71(3) & 1.27(4) \\
        \bottomrule
    \end{tabular}
\end{table}

\begin{figure}[tbh]
    \centering
    % Single column figure
    \begin{subfigure}{0.99\linewidth}
        \caption{Segment-wise Evaluations with XMD}\label{fig:av_train_test}
        \includegraphics[width=0.99\linewidth]{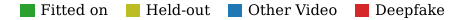}
        \includegraphics[width=0.99\linewidth]{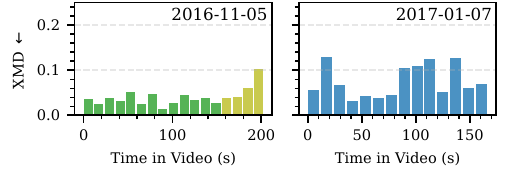}
    \end{subfigure}
    \begin{subfigure}{0.99\linewidth}
        \caption{Measurement Experiments Results Overview}\label{fig:av_results}
        \includegraphics[width=0.99\linewidth]{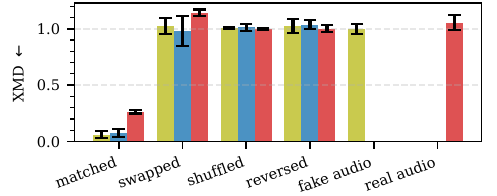} 
    \end{subfigure}
    \begin{subfigure}{0.99\linewidth}
        \caption{Audio-Visual Desync Experiments}\label{fig:av_desync}
        \includegraphics[width=0.99\linewidth]{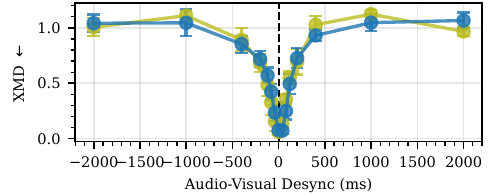}
    \end{subfigure}
    \caption{\textbf{Results for Continuous Speech Experiments.} Panel~\subref{fig:av_train_test} shows the evaluations of each individual segment measured against the fitted corpus for the two videos. The evaluation covers both the data that was used in the fit, some data from the same video that was held out, and the entire second video (which was not touched in the fit). Panel~\subref{fig:av_results} shows aggregate measures XMD (average across segments) for data from all three test cases (held-out, other video, and deepfake). Panel~\ref {fig:av_desync} shows results from a de-syncing experiment in which we manipulate the audio track relative to the video for the held-out and other video test cases.}
    \label{fig:video_audio}
\end{figure}

Despite these precautions, this experiment still shows that we can treat the video-audio pairs as single data points in a dataset, where each video-audio pair produces one pair of embeddings (at least this works in this setting when the videos are short, i.e., approx. two seconds long). However, this approach would likely not be sustainable for longer videos with more subtle details that change from frame to frame; moreover, we are not making use of the full potential of using something as specialised as AV-HuBERT.

\subsubsection{Continuous speech scenario.}
Now we turn to a different (and more faithful) approach for collecting embeddings from video data, and aim to see if XMD can pick up on contextual cues in continuous speech scenarios. This setup also simulates a low-data scenario where a little or just a single clip can be used to get XMD fitted for inference. As mentioned earlier, AV-HuBERT produces rich, frame-wise contextual representations of both audio and sound, and by transforming the data into embedding pairs running frame by frame, submitting it to XMD yields more and higher-quality data than using only a single aggregate vector per video.

\paragraph{Setup}
For this series of experiments, we use weekly address recordings published by the White House of then-President Obama (see~\ref{sec:app:data:weekly}). We aim to use just one video for fitting XMD, and use additional recordings for the comparison. 

As in the experiment above, we process the videos into mouth region-of-interest with automatic methods and convert them to greyscale. Additionally, we divide the footage into 10-second segments to simplify processing and enable segment-by-segment comparisons. Finally, we apply AV-HuBERT as a preprocessing step to process each video and audio segment into 300 contextual frame-by-frame vectors. The first video (2016-11-05) has 17 segments, and another we use (2017-01-07) has 14 segments. Additionally, we use a convincing deepfake video of Obama as a special-case comparison; it is two segments long (just 20\,s). 

We fit XMD with PCA, using 13 segments of the first video (roughly 75\%), and keep the remainder as an in-sample validation (hold-out) set. We conduct two experiments with this setup. First, we run the usual measurement experiments: correctly matched, swapped audio-visuals within segments of our own data corpus; shuffled individual frame pairs; reversed sound; mismatches where deepfake audio is overlaid on real images; and a case where real audio is overlaid on the deepfake. And second, we introduce de-synchronisations between the audio and visuals for the held-out and secondary video to see if XMD picks this up as a gradual or spontaneous artefact.

\paragraph{Analysis}
The central results are shown in Figure~\ref{fig:video_audio}. Here we show first measurements of XMD fitted on all fit segments together, and measured against each individual segment (Figure~\ref{fig:av_train_test}). They are, of course, slightly lower on the groups of instances seen during fitting, and slightly higher on the other two groups of segments. It is worth pointing out that for the second half of the 2017-01-07 address, the video is slightly zoomed in compared to the first half, which could produce a minor anomaly on the region-of-interest search (which looks for uniformly sized windows). In the second Figure~\ref{fig:av_results}, we show the segment-averaged results of the swapping, shuffling, reversal, and mismatch experiments. Only the matched deepfake result stands out and shows that, although the clip is fairly convincing, it still looks wrong for XMD when compared against real footage, as the embeddings and cross-modal pattern do not carry over.

Finally, the third Figure~\ref{fig:av_desync} shows the results of the de-synchronisation experiments. Indeed, XMD measurements from the slightly mismatched audio increase gradually with the degree of desync, and respond already at small values (40-120 ms) with noteworthy increases in cross-modal deviation. For comparison, the perceptual threshold for humans for lip sync error sits somewhere around $185.19$\,ms with a standard deviation of $42.32$\,ms~\cite{Younkin2008_desync}.

\section{Discussion}\label{sec:disc}
In this work, we introduced cross-modal deviation (XMD) as a new measure to quantify deviation from cross-modal patterns when comparing multimodal datasets. Our findings demonstrate that the proposed measure captures differences in cross-modal structure across a wide range of applications and offers exclusive or supplementary insights into existing problems of evaluation. In particular, across the four application examples, XMD proved effective both in evaluating the quality of multimodal synthetic data, in monitoring multimodal data streams, in free-text and image pairing quality assessment, and in analysing continuous speech recordings. We reiterate that these experiments are merely demonstrations and possible directions for applications where XMD may prove useful, highlighting the utility of explicitly modelling cross-modal relationships when comparing datasets, particularly in settings where dependencies between modalities carry essential information.

In summary, the experiments with synthetic data generation showed two modality-pairing cases: one where (to the best of our knowledge) no cross-modal metrics were available, and one where there have been preliminary attempts. In both cases, XMD addresses an important gap in the current evaluation scene and paves the way towards a dedicated granular approach for evaluating multi-modal data beyond measuring only the authenticity of the individual data modes. Notably, if we had to pick the best-performing generative model without considering the cross-modal perspective, we would likely have picked the `DGMs (concat)' model, at least in the ECG dataset case, because of its strong performance on single-modality metrics. Alarmingly, \emph{without the cross-modal measures, this choice would prefer a model with no regard for this performance dimension.}

In the streaming experiment, XMD separated drift that alters the relation between modalities from drift that only changes their marginal distributions: against the fixed reference, every mechanism that broke the relation was detected under all temporal patterns, whereas an age offset, mirroring and moderate prevalence shifts left the measure at its drift-free level. Beyond detection, per-component changes in canonical correlation indicate which cross-modal pattern is affected; for instance, gender flips act almost exclusively on the gender component, turning an alarm into an interpretable diagnosis. Moreover, XMD distinguishes consistent coding from inconsistent ones: an age offset applied to a whole batch passes, whereas a batch mixing offset and original ages raises the measure, as only the latter breaks the relation between the views.

The free-text quality assessment experiment is perhaps the weakest of the bunch, but still illustrates an important point. Namely, that when the cross-modal patterns become weaker or noisier (potentially unrelated free text and image representations), CCA may either overfit or tend its recovered variates towards more general unintended signals as captured by the embedding methods (CLIP is exactly for image captioning). As XMD shows, the shuffle experiments for the images start accepting accidentally correct matches, and the generated image captions come closest to the reference true texts, \emph{though critically not} scoring better than them, as we see with \texttt{CLIPScore}.

Finally, the experiments with audio-visual data show how domain-specific embedding methods (AV-HuBERT for lip-reading) can be harnessed to measure similarity of cross-modal patterns between datasets made up of many videos and audio tracks. The second experiment demonstrates that we can also change the understanding of what the embeddings track for XMD by switching to the textual temporal embeddings across a single video. Remarkably, the method also performs well in this setting, identifying de-synchronisation of audio-visual inputs and providing a measurable signal for a deepfake video of the same speaker.

%%% Strengths and Weaknesses
A key strength of XMD is its reliance on existing feature extraction techniques to recover representations rather than raw data, allowing flexibility across different data types, including text, video, image, and time-series modalities. At the same time, the dependence on feature extraction introduces sensitivity to the choice and quality of feature extraction methods, which may influence the resulting measure. In particular, since canonical correlations are invariant to affine transformations of each view, XMD is also insensitive to recoding and transformations provided that they preserve the cross-modal relation. However, as most embeddings, feature extraction, and dimensionality reduction innately discard or change the original representation of the information, it is important to consider how the chosen representation is affecting what cross-modal relation is being modelled. The clearest example of this causing an unexpected result was with the CLIP embeddings on free text as mentioned above. Using more appropriate high-fidelity embeddings and a reference dataset of sufficient size may help to improve modelling of cross-modal relationships.

Another factor worth keeping in mind is that canonical correlations depend on the variance of the projected data; thus, a query set drawn from a subpopulation can deviate from the reference even when every pair is valid, and rescaled variables may similarly also show a spurious signal despite presumed invariance, particularly if multiple features are abstracted into the same canonical variates. Furthermore, XMD quantifies the deviation of a dataset rather than of individual records: a small share of corrupted records hidden in a dataset produces a proportional response, but locating them requires further inspection, for example, of the projections onto the canonical components, or through analysis of the canonical loadings.

%%% Future works
Future work could address some of these limitations and open questions. For example, CCA assumes predominantly linear relationships, which may lead to mis-modelling when the data contains high-dimensional, non-linear interactions between views; exploring advanced CCA approaches such as Kernel CCA~\cite{Melzer2001_kcca} or Deep CCA~\cite{Andrew2013_dcca} could be worthwhile in such complex scenarios. Additionally, this paper explored only the regular CCA setting with two data views. Still, the measure could in principle be extended to three or more sets of variables using the generalised version~\cite{Carroll1968_gcca}.

%%% Conclusion
Ultimately, comparing multimodal datasets requires looking beyond the individual distributions of their constituent modalities; the relationships between them are equally fundamental. By making deviations in the cross-modal pattern, XMD provides a general and principled means of quantifying these differences that may otherwise remain invisible to conventional single-modality assessments. While the applications explored in this work illustrate only a few possibilities, they demonstrate the versatility of the proposed framework and point towards a much broader range of potential applications across different modalities and domains. We emphasise that this work is a step towards more comprehensive approaches to multimodal data comparison, evaluation, and monitoring, providing a generalisable
and modality-agnostic measure within information fusion, where differences in cross-modal structure can be measured explicitly.


\appendix
\setcounter{figure}{0} 
\setcounter{table}{0}

\section*{Acknowledgements}
A.D.L. acknowledge support from the MIST project, funded by the Novo Nordisk Foundation under grant reference number NNF25OC0103204. Besides, no special funding was received in developing this work. 

\section*{CRediT authorship contribution statement}
\textbf{Mads Benjamin Nielsen}: Conceptualization, Methodology, Software, Investigation. \textbf{Daniel Skovgaard Rasmussen}: Software, Validation, Investigation. \textbf{Francesco De Luca}: Investigation, Visualization, Software, Writing – review and editing. \textbf{Connor Simpson}: Methodology, Formal analysis. \textbf{Muhammad Rajabinasab}: Investigation, Methodology, Software, Formal analysis,  Validation, Visualization, Writing – review and editing. \textbf{Anton Danholt Lautrup}: Conceptualization, Methodology, Visualization, Software, Investigation, Data Curation, Writing - Original Draft, Supervision, Project administration.

\section*{Declaration of generative AI use}
During the preparation of this work, the authors used various generative AI tools (ChatGPT, Claude, Copilot, etc.) for assisting with coding, text editing, and proofreading. After using these aids, the authors critically reviewed and edited the content as needed and take full responsibility for the content of the published article.

Additionally, for the first and third case studies, the goal of the experiments is to investigate the capabilities of generative AI for synthesising data modalities. We made use of the tools mentioned in the main text, and have clearly marked the datasets published with the supplement as AI-generated. 

Finally, for the fourth case study, we made use of tools available online to generate a convincing deepfake video of a now-living person. We considered whether it was appropriate to include it with the materials. Still, we ultimately decided it was in the interest of research to limit the sharing of misinformation online, and we made our best efforts to mark it for research use only.

\section{Datasets}\label{sec:app:data}

\begin{table*}[]
    \centering
    % Double column table
    \caption{External datasets used in this study.}
    \label{tab:data}
    \renewcommand*{\arraystretch}{0.7}
    \begin{tabular}{llll}
    \toprule
        Dataset & Modalities & Licence & Link \\
        \midrule
        PTB-XL ECG & Tab., TS & CC BY 4.0 &\href{https://physionet.org/content/ptb-xl/1.0.1/}{PhysioNet} \\
        UTKFace & Tab., Img.  & \href{https://github.com/aicip/UTKFace/blob/master/README.md#License-Claim}{Non-commercial} & \href{https://susanqq.github.io/UTKFace/}{GitHub.io} \\
        Petfinder.my & Tab., Img., Text  & \href{https://www.kaggle.com/competitions/petfinder-adoption-prediction/rules#7-competition-data}{Competition rules} & \href{https://www.kaggle.com/competitions/petfinder-adoption-prediction}{Kaggle} \\
        Wikipedia Movie Plots & Text & CC BY-SA 4.0 & \href{https://www.kaggle.com/datasets/jrobischon/wikipedia-movie-plots}{Kaggle} \\
        GRID audiovisual & Audio, Video  & CC BY 4.0 & \href{https://spandh.dcs.shef.ac.uk/gridcorpus/}{University of Sheffield} \\
        Your Weekly Address & Audio, Video, Text  & CC BY 3.0 & \href{https://obamawhitehouse.archives.gov/briefing-room/weekly-address}{obamawhitehouse}\\
        \bottomrule
    \end{tabular}
\end{table*}

In this appendix, we properly introduce the datasets employed in this study. Additionally, we introduce our dummy dataset \emph{Circles and Waves}. The code necessary to generate and prepare the datasets is found in the supplementary codebase. 

\subsection{Circles and Waves}\label{sec:app:data:caw}
In the preliminary exploration of XMD, we work with a multimodal dummy dataset where the distributions in the marginal, multivariate, and cross-modal spaces are known by design. The dataset features tabular, image, and time-series modalities that are connected in predictable ways through the tabular view.

The dataset contains five tabular features, \texttt{T1}-\texttt{T5}, each drawn from a known distribution. \texttt{T1} and \texttt{T2} are jointly drawn from a bivariate Gaussian with means of 50, standard deviation 10 and covariance 0.7. Variables \texttt{T3} and \texttt{T4} are drawn independently from a uniform distribution on [0, 1]. \texttt{T5} is drawn from a standard Gaussian ($\mathcal{N}(0,1)$).

Each tabular row is connected to a corresponding image and time-series entry. The images are size $128\times128$ and feature a centred coloured circle on a black background. The size and the brightness of the circle are both derived from \texttt{T1}; size is mapped to a bounded range, whereas brightness has some noise added ($\mathcal{N}(0,5)$) and is then clipped. The colour (hue) of the circles is generated as a right-skewed distribution determined by the product of tabular features \texttt{T3} and \texttt{T4}. The time series entries are single-channel sine waves with 64 time-step measurements, with a small noise grain added to the final value ($\mathcal{N}(0,0.1)$). The amplitude is determined by \texttt{T2}, frequency by the product of \texttt{T2} and \texttt{T4}, and \texttt{T5} is rescaled for phase shifting.

\subsection{PTB-XL ECG Subset}\label{sec:app:data:ptbxl}
PTB-XL electrocardiography (ECG) dataset~\cite{Wagner2020_ptbxl} is a large dataset of $21{,}799$ clinical 12-lead ECGs from $18{,}869$ patients of 10 second length. 

For purposes of our experiment, we use only a small subset comprising data from the first 2000 individuals, of which we keep only complete records ($1610$). Additionally, we only use \textsc{Lead II} of the ECG signal, which is the most commonly used lead in clinical practice, and we will limit the maximum length of the time-series to 200 time steps, which corresponds to 2 seconds of ECG data at the downsampled sampling frequency of 100 Hz.

The dataset includes metadata (age, sex, weight) and SCP codes (diagnostic codes derived from the ECG signal by medical experts). We consulted a medically inclined colleague to select a subset of SCP codes deemed plausible to observe in the narrowed 2-second time window. The SCP codes we use are: \textsc{rvh, hvolt, lvolt, lowt, clbbb, crbbb, lngqt, 1avb, ilbbb, bigu, lpr, sr, afib, aflt, 3avb, stach}, and we keep \textsc{norm} as a binarised label for the generative models that work with a designated outcome variable (viz. TimeGAN and TimeVAE).

\subsection{UTKFace Large Scale Face Dataset}\label{sec:app:data:utk}
Another dataset we use in two of the main paper experiments is the UTKFace database.%~\cite{Zhang2017_utkface}.
This dataset consists of over $20{,}000$ images of faces spanning ages from $0$ to $116$ years, annotated with age, gender, and ethnicity (White, Black, Asian, Indian, and Others). For the purpose of the experiments, we use the ``aligned and cropped'' version of the picture dataset where all faces are positioned and scaled uniformly.

For the drift experiments, samples with missing annotations are removed, and age, gender, and ethnicity form the tabular view, with age standardised and gender and ethnicity ordinally encoded. In each of five repetitions, the reference dataset $D_0$ of $3000$ samples is drawn uniformly at random, and the remaining samples form the stream pool, from which $30$ batches of $100$ samples are drawn in a fixed order, so that all drift scenarios of a repetition share the same clean samples. Drift is applied to the first samples of each batch according to the drift schedule: tabular mechanisms modify the records, image mechanisms corrupt the images before feature extraction, and population shifts draw the drifted samples from the corresponding subpopulation of the stream pool without modifying them. The image view consists of DINOv2-small embeddings~\cite{Oquab2024_dino}, computed once per image, corruption and severity. A further $1000$ clean pairs from the stream pool, separate to $D_0$, serve as held-out data for the calibration.

\subsection{Petfinder.my Dataset}\label{sec:app:data:pets}
The Petfinder.my dataset is a Kaggle competition dataset that features tabular, image, and text data views that together constitute a pet adoption posting on the Malaysian animal welfare platform of the same name. For data preparation, we keep only complete entries and drop all but the first image (if multiple are available for the same pet), as well as entries that are written in Malaysian rather than English. In addition, we omit several variables from the tabular view, namely: Name, RescuerID, PetID, State, VideoAmt, and PhotoAmt, leaving 17 features such as age, breed, sex, colour, adoption fee, and health-related variables. Out of 14525 eligible postings after filtering, we use 5000 uniformly sampled records in our experiment.

\subsection{Wikipedia Movie Plots}\label{sec:app:data:movie}
This dataset is a Kaggle dataset that contains various information on 32k movies scraped from Wikipedia. We use only 1000 elements randomly drawn from the `plot' column, as a means of out-of-distribution text in the experiments with the Petfinder.my dataset. 

\subsection{GRID audiovisual sentence corpus}\label{sec:app:data:grid}
The GRID lip reading data we use is from a large multi-talker audiovisual sentence corpus originally made to support joint computational-behavioural studies in speech perception. The dataset is hosted by the University of Sheffield and consists of high-quality audio and video (facial) recordings of 1000 sentences spoken by each of 34 talkers (18 male, 16 female). Sentences are of the form "put red at G9 now", and each is approximately 2 seconds long.

We use only data from the first two speakers, sampled uniformly across the 1000 available utterances. 

\subsection{White House Weekly Address Data}\label{sec:app:data:weekly}
The weekly addresses data we use is archived videos downloaded from \href{https://obamawhitehouse.archives.gov/briefing-room/weekly-address}{\texttt{obamawhitehouse.archives.gov}}. We use just two videos, which are arbitrarily chosen: the one from 2016-11-05 (progress made / Affordable Care Act), and the one from 2017-01-07 (farewell address). We preprocessed the videos by finding the mouth region using \texttt{dlib} and \texttt{opencv}; all frames/audio segments without a central mouth `region-of-interest' were discarded (e.g., intros, splash screens, and non-person footage).

In addition, we also generate a deepfake video that uses the same premise as the weekly addresses: the same kind of background, apparent camera setup, and an artificially generated but convincing President Obama, speaking the following text:
\begin{lstlisting}
Hello. The person you are watching isn't really here; and these words were never spoken. This clip is a deepfake generated for research to test crossmodal adherence: how closely the lips, voice, and expression stays in sync. If you noticed anything slightly off, that is exactly what we are measuring. Thanks for watching, and stay sceptical of what you see online. 
\end{lstlisting}
This deepfake video was then preprocessed in the same way as the other two videos and used in our experiments. We used the service hosted at \url{https://trumpaivoice.net/} [accessed: 10-11-2026] for generating the footage.

\section{Prompts for LLM Experiments}\label{sec:app:prompts}
For building the LLM-generated pet adoption notice that we use in the comparison, we make use of a structured prompt strategy that attempts to capture the diversity in human-generated responses with different personas, objectives, and distinct styles. Common between the prompts is the following system prompt and user input scaffold:
\begin{lstlisting}
[SYSTEM]: You write pet adoption listings as they appear on a pet adoption website, imitating the style of real people who post them. Real posts are messy, uneven and personal. They are not marketing copy. Only use the facts you are given; never add details that contradict them. You do not need to mention every fact. No emojis, no hashtags, no formatting, no title. Output only the listing text.

[USER]: Examples of real listings (for other pets, for style only; do not copy their content): 
{number of examples}

Now write a new listing for a {type}, as {persona}.
{instruction}
{known facts}

[PREFILL]: {prefill}
\end{lstlisting}
For each of the parts shown with curly brackets, things are inserted at an individual pet profile level. We infer the frequencies of short, medium, and long texts, as well as the direct mentions of pet characteristics from the training data. For each pet posting we generate, we sample a post length and add a \texttt{number of examples} that fit within that same length profile. Then we read the pet \texttt{type} from the current record, and roll a random \texttt{persona} from a list (e.g., the owner, the finder, a shelter volunteer, etc.). The \texttt{instruction} is set to ask for a text of the correct length profile, and a number of \texttt{known facts} are sampled from the record with the natural frequencies of each characteristic in mind (the number is also adjusted based on the length profile). Finally, we add two tokens of \texttt{prefill} randomly sampled from the start of a text that fit the correct length. 

An example of a long response generated by Qwen 3 8B is provided below, generated with the persona: ``the owner, who has to give the pet up and explains why'', and two pieces of known facts: that there are three animals in the listing and that they are not sterilised. 
\begin{lstlisting}
A female dog, 2 years old, and her two puppies are being rehomed. We had to make this decision due to a sudden job relocation that's not flexible. The puppies are 8 weeks old and have been with us since birth. The mom is spayed, but the puppies are not yet. We've had them for a little over a year and they're all very bonded. The mom is a calm, loving dog and the puppies are playful and curious. We've tried to find a new home for them but the situation is urgent. The puppies are still very young and need a stable, loving environment. We're looking for someone who can commit to their care and development. They are all up to date on vaccinations and have been well cared for. We hope to find a new family who can give them the love and attention they deserve. Please message me if you're interested in learning more.
\end{lstlisting}

For the final experiment with the vision-language model (Qwen 3 VL 2B Instruct), the prompt provided alongside the images is:
\begin{lstlisting}
Describe what you see in this photo of a pet in 1-3 sentences. 
Mention only what is visible: the animal's species, coloring, fur, pose, surroundings and condition. 
Do not guess its name, age or breed.
\end{lstlisting}

\bibliographystyle{elsarticle-num} 
\bibliography{bibliography}

@book{Anderson2003,
  title     = "An introduction to multivariate statistical analysis",
  author    = "Anderson, T.W.",
  publisher = "Wiley",
  series    = "Wiley Ser. Probab. Statist.",
  edition   =  3,
  month     =  jul,
  year      =  2003,
}

@inproceedings{Andrew2013_dcca,
  author       = {Galen Andrew and
                  Raman Arora and
                  Jeff A. Bilmes and
                  Karen Livescu},
  title        = {Deep Canonical Correlation Analysis},
  booktitle    = {{ICML} {(3)}},
  series       = {{JMLR} Workshop and Conference Proceedings},
  pages        = {1247--1255},
  publisher    = {JMLR.org},
  year         = {2013}
}

@inproceedings{Basile2025_ID,
  author = {Basile, Lorenzo and Acevedo, Santiago and Bortolussi, Luca and Anselmi, Fabio and Rodriguez, Alex},
 booktitle = {International Conference on Learning Representations},
 editor = {Y. Yue and A. Garg and N. Peng and F. Sha and R. Yu},
 pages = {31989--32014},
 title = {Intrinsic Dimension Correlation: uncovering nonlinear connections in multimodal representations},
 volume = {2025},
 year = {2025}
}

@inproceedings{Carroll1968_gcca,
  title={Generalization of canonical correlation analysis to three of more sets of variables},
  author={Carroll, J Douglas},
  pages = {227--228},
  booktitle={Proceedings of the APA 76th Annual Convention},
  address = {San Francisco, CA, USA},
  publisher = {Am. Psych. Assoc.},
  year={1968}
}

@article{Chalise2012_scca,
  author       = {Prabhakar Chalise and
                  Brooke L. Fridley},
  title        = {Comparison of penalty functions for sparse canonical correlation analysis},
  journal      = {Comput. Stat. Data Anal.},
  volume       = {56},
  number       = {2},
  pages        = {245--254},
  year         = {2012},
  doi          = {10.1016/j.csda.2011.07.012},
}

@misc{Chen2015_ms_coco,
      title={Microsoft COCO Captions: Data Collection and Evaluation Server}, 
      author={Xinlei Chen and Hao Fang and Tsung-Yi Lin and Ramakrishna Vedantam and Saurabh Gupta and Piotr Dollar and C. Lawrence Zitnick},
      year={2015},
      eprint={1504.00325},
      archivePrefix={arXiv},
      note={(preprint)},
}

@article{Dempster2020_rocket,
  author       = {Angus Dempster and
                  Fran{\c{c}}ois Petitjean and
                  Geoffrey I. Webb},
  title        = {{ROCKET:} exceptionally fast and accurate time series classification
                  using random convolutional kernels},
  journal      = {Data Min. Knowl. Discov.},
  volume       = {34},
  number       = {5},
  pages        = {1454--1495},
  year         = {2020},
  doi={10.1007/s10618-020-00701-z},
}

@misc{Desai2021_timevae,
    author      = {Abhyuday Desai and
                    Cynthia Freeman and
                    Zuhui Wang and 
                    Ian Beaver},
    title       = {TimeVAE: A Variational Auto-Encoder for Multivariate Time Series Generation},
    year        = {2021},
  eprinttype   = {arXiv},
  note={(preprint)},
  eprint       = {2111.08095},
}

@misc{DeVries2019_fjd,
  author       = {Terrance DeVries and
                  Adriana Romero and
                  Luis Pineda and
                  Graham W. Taylor and
                  Michal Drozdzal},
  title        = {On the Evaluation of Conditional GANs},
  year         = {2019},
  eprinttype   = {arXiv},
  note={(preprint)},
  eprint       = {1907.08175},
}

@article{Dong2026_img_text_matching,
  author       = {Chunlong Dong and
                  Caiying Wei},
  title        = {A review for image-text matching from deep learning perspective},
  journal      = {Inf. Fusion},
  volume       = {126},
  pages        = {103453},
  year         = {2026}
}

@inproceedings{Durkan2019,
  author       = {Conor Durkan and
                  Artur Bekasov and
                  Iain Murray and
                  George Papamakarios},
  title        = {Neural Spline Flows},
  booktitle    = {NeurIPS},
  pages        = {7509--7520},
  year         = {2019}
}

@article{FangL2016_jcca,
  author       = {Jian Fang and
                  Dongdong Lin and
                  S. Charles Schulz and
                  Zongben Xu and
                  Vince D. Calhoun and
                  Yu{-}Ping Wang},
  title        = {Joint sparse canonical correlation analysis for detecting differential
                  imaging genetics modules},
  journal      = {Bioinform.},
  volume       = {32},
  number       = {22},
  pages        = {3480--3488},
  year         = {2016},
  doi          = {10.1093/bioinformatics/btw485},
}

@ARTICLE{Gu2018_loadings,
  title     = "Simultaneous canonical correlation analysis with invariant
               canonical loadings",
  author    = "Gu, Fei and Wu, Hao",
  journal   = "Behaviormetrika",
  publisher = "Springer Science and Business Media LLC",
  month     =  oct,
  volume    = 45,
  pages     = "111–132",
  year      =  2018,
  doi = "10.1007/s41237-017-0042-8"
}

@article{Hardoon2004_retr,
  author       = {David R. Hardoon and
                  S{\'{a}}ndor Szedm{\'{a}}k and
                  John Shawe{-}Taylor},
  title        = {Canonical Correlation Analysis: An Overview with Application to Learning
                  Methods},
  journal      = {Neural Comput.},
  volume       = {16},
  number       = {12},
  pages        = {2639--2664},
  year         = {2004},
  doi          = {10.1162/0899766042321814},
}

@article{Hardoon2007_fmri,
  author       = {David R. Hardoon and
                  Janaina Mour{\~{a}}o Miranda and
                  Michael J. Brammer and
                  John Shawe{-}Taylor},
  title        = {Unsupervised analysis of fMRI data using kernel canonical correlation},
  journal      = {NeuroImage},
  volume       = {37},
  number       = {4},
  pages        = {1250--1259},
  year         = {2007},
  doi          = {10.1016/j.neuroimage.2007.06.017},
}

@inproceedings{Hessel2021_clipscore,
  author       = {Jack Hessel and
                  Ari Holtzman and
                  Maxwell Forbes and
                  Ronan Le Bras and
                  Yejin Choi},
  title        = {CLIPScore: {A} Reference-free Evaluation Metric for Image Captioning},
  booktitle    = {{EMNLP} {(1)}},
  pages        = {7514--7528},
  publisher    = {Association for Computational Linguistics},
  year         = {2021}
}

@inproceedings{Ho2020,
  author = {Ho, Jonathan and Jain, Ajay and Abbeel, Pieter},
 booktitle = {Advances in Neural Information Processing Systems},
 editor = {H. Larochelle and M. Ranzato and R. Hadsell and M.F. Balcan and H. Lin},
 pages = {6840--6851},
 publisher = {Curran Associates, Inc.},
 title = {Denoising Diffusion Probabilistic Models},
 volume = {33},
 year = {2020}
}

@article{Hotelling1936,
  title     = "Relations between two sets of variates",
  author    = "Hotelling, H.",
  journal   = "Biometrika",
  publisher = "JSTOR",
  doi = {10.1007/978-1-4612-4380-9\_14},
  volume    =  28,
  number    = "3/4",
  pages     = "321",
  month     =  dec,
  year      =  1936
}

@article{Hubert1985_cc,
  title={Comparing partitions},
  author={Hubert, Lawrence and Arabie, Phipps},
  journal={J. Classif.},
  volume={2},
  number={1},
  pages={193--218},
  year={1985},
  doi = {10.1007/bf01908075},
  publisher={Springer}
}

@inproceedings{Kornblith2019,
  author       = {Simon Kornblith and
                  Mohammad Norouzi and
                  Honglak Lee and
                  Geoffrey E. Hinton},
  title        = {Similarity of Neural Network Representations Revisited},
  booktitle    = {{ICML}},
  series       = {Proc. Mach. Learn. Res.},
  volume       = {97},
  pages        = {3519--3529},
  publisher    = {{PMLR}},
  year         = {2019}
}

@article{Lautrup2026_dgms,
      title={Disjoint Generation of Synthetic Data}, 
      author={Anton Danholt Lautrup and 
              Muhammad Rajabinasab and 
              Tobias Hyrup and 
              Arthur Zimek and 
              Peter {Schneider-Kamp}},
    journal={Trans. Mach. Learn. Res.},
    year={2026},
    url={https://openreview.net/forum?id=LSzXkAWBKI},
}

@article{Lundberg2025_deepfakes,
  author       = {Ebba Lundberg and
                  Peter Mozelius},
  title        = {The potential effects of deepfakes on news media and entertainment},
  journal      = {{AI} Soc.},
  volume       = {40},
  number       = {4},
  pages        = {2159--2170},
  year         = {2025},
  doi          = {10.1007/s00146-024-02072-1},
}

@article{Li2026_fusion,
  author       = {Songtao Li and
                  Hao Tang},
  title        = {Multimodal Alignment and Fusion: {A} Survey},
  journal      = {Int. J. Comput. Vis.},
  volume       = {134},
  number       = {3},
  pages        = {103},
  year         = {2026},
}

@inproceedings{Lowe1999_sift,
  author       = {David G. Lowe},
  title        = {Object Recognition from Local Scale-Invariant Features},
  booktitle    = {{ICCV}},
  pages        = {1150--1157},
  publisher    = {{IEEE} Computer Society},
  year         = {1999}
}

@article{Lu2023,
  title = {Review of Anomaly Detection Algorithms for Data Streams},
  volume = {13},
  doi = {10.3390/app13106353},
  number = {10},
  journal = {Appl. Sci.},
  publisher = {MDPI AG},
  author = {Lu,  Tianyuan and Wang,  Lei and Zhao,  Xiaoyong},
  year = {2023},
  month = May,
  pages = {6353}
}

@inproceedings{Melzer2001_kcca,
  series       = {Lect. Notes Comput. Sci.},
  author       = {Thomas Melzer and
                  Michael Reiter and
                  Horst Bischof},
  title        = {Nonlinear Feature Extraction Using Generalized Canonical Correlation
                  Analysis},
  booktitle    = {{ICANN}},
  pages        = {353--360},
  publisher    = {Springer},
  year         = {2001}
}

@article{Oquab2024_dino,
  author       = {Maxime Oquab and
                  Timoth{\'{e}}e Darcet and
                  Th{\'{e}}o Moutakanni and
                  Huy V. Vo and
                  Marc Szafraniec and
                  Vasil Khalidov and
                  Pierre Fernandez and
                  Daniel Haziza and
                  Francisco Massa and
                  Alaaeldin El{-}Nouby and
                  Mido Assran and
                  Nicolas Ballas and
                  Wojciech Galuba and
                  Russell Howes and
                  Po{-}Yao Huang and
                  Shang{-}Wen Li and
                  Ishan Misra and
                  Michael Rabbat and
                  Vasu Sharma and
                  Gabriel Synnaeve and
                  Hu Xu and
                  Herv{\'{e}} J{\'{e}}gou and
                  Julien Mairal and
                  Patrick Labatut and
                  Armand Joulin and
                  Piotr Bojanowski},
  title        = {DINOv2: Learning Robust Visual Features without Supervision},
  journal      = {Trans. Mach. Learn. Res.},
  volume       = {2024},
  year         = {2024},
}

@misc{Qian2023_synthcity,
    author    = {Zhaozhi Qian and 
        Bogdan{-}Constantin Cebere and 
               Mihaela {van der Schaar}},
    title     = {Synthcity: facilitating innovative use cases of synthetic data in different data modalities},
    year      = {2023},
   archivePrefix={arXiv},
   note={(preprint)},
   eprint       = {2301.07573},
}

@inproceedings{Radford2021_clip,
  author       = {Alec Radford and
                  Jong Wook Kim and
                  Chris Hallacy and
                  Aditya Ramesh and
                  Gabriel Goh and
                  Sandhini Agarwal and
                  Girish Sastry and
                  Amanda Askell and
                  Pamela Mishkin and
                  Jack Clark and
                  Gretchen Krueger and
                  Ilya Sutskever},
  title        = {Learning Transferable Visual Models From Natural Language Supervision},
  booktitle    = {{ICML}},
  series       = {Proceedings of Machine Learning Research},
  pages        = {8748--8763},
  publisher    = {{PMLR}},
  year         = {2021}
}

@inproceedings{Rajabinasab2025_pca,
  author       = {Muhammad Rajabinasab and
                  Anton Danholt Lautrup and
                  Arthur Zimek},
  title        = {Metrics for Inter-Dataset Similarity with Example Applications in
                  Synthetic Data and Feature Selection Evaluation},
  booktitle    = {{SDM}},
  pages        = {527--537},
  publisher    = {{SIAM}},
  year         = {2025}
}

@article{Schafer2015_boss,
  title={The BOSS is concerned with time series classification in the presence of noise},
  author={Sch{\"a}fer, Patrick},
  journal={Data Min. Knowl. Discov.},
  volume={29},
  number={6},
  pages={1505--1530},
  year={2015},
  publisher={Springer}
}

@inproceedings{Shi2022_avhubert,
  author       = {Bowen Shi and
                  Wei{-}Ning Hsu and
                  Kushal Lakhotia and
                  Abdelrahman Mohamed},
  title        = {Learning Audio-Visual Speech Representation by Masked Multimodal Cluster
                  Prediction},
  booktitle    = {{ICLR}},
  pages = {},
  publisher    = {OpenReview.net},
  year         = {2022}
}

@misc{Soloveitchik2021,
  author       = {Michael Soloveitchik and
                  Tzvi Diskin and
                  Efrat Morin and
                  Ami Wiesel},
  title        = {Conditional Frechet Inception Distance},
  year         = {2021},
  eprinttype   = {arXiv},
  eprint       = {2103.11521},
  note={(preprint)},
}

@article{Stolte2024_surv,
  title = {Methods for quantifying dataset similarity: a review, taxonomy and comparison},
  volume = {18},
  xdoi = {10.1214/24-ss149},
  journal = {Stat. Surv.},
  publisher = {Institute of Mathematical Statistics},
  author = {Stolte,  Marieke and Kappenberg,  Franziska and Rahnenf\"{u}hrer,  J\"{o}rg and Bommert,  Andrea},
  year = {2024},
  month = jan 
}

@article{Su2027,
  title = {Multi-Level collaborative optimization for Multi-Modal media manipulation detection and grounding},
  volume = {139},
  ISSN = {1566-2535},
  DOI = {10.1016/j.inffus.2026.104773},
  journal = {Information Fusion},
  publisher = {Elsevier BV},
  author = {Su,  Wenwen and Guo,  Zhiqing and Wang,  Liejun and Yang,  Gaobo},
  year = {2027},
  month = Mar,
  pages = {104773}
}

@article{Tola2010_daisy,
  author       = {Engin Tola and
                  Vincent Lepetit and
                  Pascal Fua},
  title        = {{DAISY:} An Efficient Dense Descriptor Applied to Wide-Baseline Stereo},
  journal      = {{IEEE} Trans. Pattern Anal. Mach. Intell.},
  volume       = {32},
  number       = {5},
  pages        = {815--830},
  year         = {2010},
  doi          = {10.1109/tpami.2009.77},
}

@inproceedings{Vinokourov2002_text,
  author       = {Alexei Vinokourov and
                  John Shawe{-}Taylor and
                  Nello Cristianini},
  title        = {Inferring a Semantic Representation of Text via Cross-Language Correlation
                  Analysis},
  booktitle    = {{NIPS}},
  pages        = {1473--1480},
  publisher    = {{MIT} Press},
  year         = {2002}
}

@article{Waaijenborg2009_snps,
  author       = {Sandra Waaijenborg and
                  Aeilko H. Zwinderman},
  title        = {Correlating multiple SNPs and multiple disease phenotypes: penalized
                  non-linear canonical correlation analysis},
  journal      = {Bioinform.},
  volume       = {25},
  number       = {21},
  pages        = {2764--2771},
  year         = {2009},
  doi          = {10.1093/bioinformatics/btp491},
}

@inproceedings{Wu2013_omdsl,
  author       = {Pengcheng Wu and
                  Steven C. H. Hoi and
                  Hao Xia and
                  Peilin Zhao and
                  Dayong Wang and
                  Chunyan Miao},
  title        = {Online multimodal deep similarity learning with application to image
                  retrieval},
  booktitle    = {{ACM} Multimedia},
  pages        = {153--162},
  publisher    = {{ACM}},
  year         = {2013}
}

@article{Wagner2020_ptbxl,
  title     = "{PTB-XL}, a large publicly available electrocardiography dataset",
  author    = "Wagner, Patrick and Strodthoff, Nils and Bousseljot, Ralf-Dieter
               and Kreiseler, Dieter and Lunze, Fatima I and Samek, Wojciech
               and Schaeffter, Tobias",
  journal   = "Sci. Data",
  publisher = "Springer Science and Business Media LLC",
  volume    =  7,
  pages     = "154",
  year      =  2020,
}

@inproceedings{Yoon2019_timegan,
  author       = {Jinsung Yoon and
                  Daniel Jarrett and
                  Mihaela van der Schaar},
  title        = {Time-series Generative Adversarial Networks},
  booktitle    = {NeurIPS},
  pages        = {5509--5519},
  year         = {2019}
}

@article{Yoon2020,
  author       = {Jinsung Yoon and
                  Lydia N. Drumright and
                  Mihaela {van der Schaar}},
  title        = {Anonymization Through Data Synthesis Using Generative Adversarial
                  Networks {(ADS-GAN)}},
  journal      = {{IEEE} J. Biomed. Health Informatics},
  publisher = {Institute of Electrical and Electronics Engineers ({IEEE})},
  volume       = {24},
  number       = {8},
  pages        = {2378--2388},
  year         = {2020},
  doi          = {10.1109/jbhi.2020.2980262},
}

@misc{qwen3technicalreport,
      title={Qwen3 Technical Report}, 
      author={{Qwen Team}},
      year={2025},
      eprint={2505.09388},
      archivePrefix={arXiv},
      note={(preprint)},
}

@article{Gama2014_drift,
  author       = {Jo{\~{a}}o Gama and
                  Indre Zliobaite and
                  Albert Bifet and
                  Mykola Pechenizkiy and
                  Abdelhamid Bouchachia},
  title        = {A survey on concept drift adaptation},
  journal      = {{ACM} Comput. Surv.},
  volume       = {46},
  number       = {4},
  pages        = {44:1--44:37},
  year         = {2014},
  doi          = {10.1145/2523813},
}

@article{Younkin2008_desync,
  author       = {Audrey Younkin and
                  Philip J. Corriveau},
  title        = {Determining the Amount of Audio-Video Synchronization Errors Perceptible
                  to the Average End-User},
  journal      = {IEEE Trans. Broadcast.},
  volume       = {54},
  number       = {3},
  pages        = {623--627},
  year         = {2008},
  doi          = {10.1109/tbc.2008.2002102},
}

@article{Zhang2026_lowquality,
  author    = {Qingyang Zhang and Yake Wei and Zongbo Han and Huazhu Fu and Xi Peng and Qinghua Hu and Cheng Deng and Cai Xu and Jie Wen and Di Hu and Changqing Zhang},
  title     = {Multimodal fusion on low-quality data: {A} comprehensive survey},
  journal   = {Inf. Fusion},
  volume    = {135},
  pages     = {104437},
  year      = {2026},
  doi       = {10.1016/J.INFFUS.2026.104437}
}

@article{Krones2025_health,
  author    = {Felix Krones and Umar Marikkar and Guy Parsons and Adam Szmul and Adam Mahdi},
  title     = {Review of multimodal machine learning approaches in healthcare},
  journal   = {Inf. Fusion},
  volume    = {114},
  pages     = {102690},
  year      = {2025},
  doi       = {10.1016/J.INFFUS.2024.102690}
}

@article{Cai2025_dpsyn,
  author    = {Xiaohong Cai and Yi Sun and Zhaowen Lin and Ripeng Li and Tianwei Cai},
  title     = {Differentially private synthetic data generation for robust information fusion},
  journal   = {Inf. Fusion},
  volume    = {124},
  pages     = {103373},
  year      = {2025},
  doi       = {10.1016/J.INFFUS.2025.103373}
}

@article{Barboza2025_incades,
  author    = {Eduardo V. L. Barboza and Paulo R. Lisboa de Almeida and Alceu de Souza Britto Jr. and Robert Sabourin and Rafael M. O. Cruz},
  title     = {{IncA-DES}: An incremental and adaptive dynamic ensemble selection approach using online {K-d} tree neighborhood search for data streams with concept drift},
  journal   = {Inf. Fusion},
  volume    = {123},
  pages     = {103272},
  year      = {2025},
  doi       = {10.1016/J.INFFUS.2025.103272}
}

@article{LizLopez2024_avmanip,
  author    = {Helena Liz{-}L{\'{o}}pez and Mamadou Keita and Abdelmalik Taleb{-}Ahmed and Abdenour Hadid and Javier Huertas{-}Tato and David Camacho},
  title     = {Generation and detection of manipulated multimodal audiovisual content: Advances, trends and open challenges},
  journal   = {Inf. Fusion},
  volume    = {103},
  pages     = {102103},
  year      = {2024},
  doi       = {10.1016/J.INFFUS.2023.102103}
}

\end{document}